\documentclass[a4paper,fleqn]{cas-sc}
\ifdefined\iflatexml\else
  \expandafter\newif\csname iflatexml\endcsname
\fi

\usepackage{graphicx}
\usepackage{algorithm}
\usepackage{algpseudocode}
\usepackage{mathtools}
\usepackage[normalem]{ulem}
\usepackage{longtable}
\usepackage{array} 
\usepackage{booktabs}
\usepackage{enumitem}
\usepackage{makecell}
\usepackage{csquotes}
\usepackage{amsmath,amssymb,amsthm}
\usepackage[authoryear,longnamesfirst]{natbib}
\usepackage{lastpage}

\def\tsc#1{\csdef{#1}{\textsc{\lowercase{#1}}\xspace}}
\tsc{WGM}
\tsc{QE}

\begin{document}
\let\WriteBookmarks\relax
\def\floatpagepagefraction{1}
\def\textpagefraction{.001}

\shorttitle{Learning-Guided ALNS for Guillotine Container Loading}    

\shortauthors{Pretterhofer et al.}  

\title [mode = title]{Learning-Guided ALNS for Guillotine Container Loading with Practical Constraints}  

\iflatexml
    \author{
    Isabel Pretterhofer\textsuperscript{1,*}\\
    \texttt{isabel.pretterhofer@tugraz.at}
    \and
    Eranda \c{C}ela\textsuperscript{1}\\
    \texttt{cela@math.tugraz.at}
    \and
    Bettina Klinz\textsuperscript{1}\\
    \texttt{klinz@math.tugraz.at}
    \and
    Stefan Lendl\textsuperscript{2}\\
    \texttt{stefan.lendl@s2-data.at}
    \and
    David Pisinger\textsuperscript{3}\\
    \texttt{dapi@dtu.dk}
    \and
    Paul Tabatabai\textsuperscript{2}\\
    \texttt{paul.tabatabai@s2-data.at}
    \and
    \textsuperscript{1}Institute of Discrete Mathematics,
    Graz University of Technology, Graz, Austria
    \and
    \textsuperscript{2}S2data GmbH, Graz, Austria
    \and
    \textsuperscript{3}DTU Management,
    Technical University of Denmark, Kgs. Lyngby, Denmark
    \and
    \textsuperscript{*}Corresponding author
  }
\else

\author[1]{Isabel Pretterhofer}

\cormark[1]
\ead{isabel.pretterhofer@tugraz.at}
\credit{ Conceptualization, Methodology, Software, Investigation, Writing - Original Draft}

\author[1]{Eranda \c{C}ela}[orcid=0000-0002-5099-8804]
\ead{cela@math.tugraz.at}

\credit{Conceptualization, Methodology, Supervision, Writing - Review \& Editing}

\affiliation[1]{organization={Institute of Discrete Mathematics, Graz University of Technology},
            addressline={Steyrergasse 30}, 
            city={A-8010 Graz}, 
            country={Austria}}

\author[1]{Bettina Klinz}[orcid=0000-0002-6156-688X] 
\credit{Conceptualization, Methodology, Supervision, Writing - Review \& Editing, Funding acquisition, Project administration}

\ead{klinz@math.tugraz.at}

\author[2]{Stefan Lendl}[orcid=0000-0002-5660-5397]
\ead{stefan.lendl@s2-data.at}
\affiliation[2]{organization={S2data GmbH},
            addressline={Am Eisernen Tor 5}, 
            city={A-8010 Graz},
            country={Austria}}
\credit{Conceptualization, Methodology, Writing - Review \& Editing, Funding acquisition, Project administration}

\author[3]{David Pisinger}[orcid=0000-0001-7695-9662]
\affiliation[3]{organization={DTU Management, Technical University of Denmark},
            addressline={Akademivej 358}, 
            city={DK-2800 Kgs. Lyngby},
            country={Denmark}}
\ead{dapi@dtu.dk}
\credit{Conceptualization, Methodology,  Supervision, Writing - Original Draft,  Funding acquisition}

\author[2]{Paul Tabatabai}
\ead{paul.tabatabai@s2-data.at}
\credit{Conceptualization, Methodology, Software, Writing - Review \& Editing
}

\cortext[1]{Corresponding author}

\fi

\begin{abstract}
 The aim of the Single Container Loading Problem is to select and orthogonally arrange a subset of three-dimensional boxes within a container while maximizing volume utilization. We consider a guillotine-constrained variant and incorporate support, orientation, priority, positioning, stacking, weight, and load-balancing constraints. To address this problem, we propose a block-based Adaptive Large Neighborhood Search that operates on a guillotine-tree representation and uses specialized destroy and repair operators. The search temporarily permits infeasible solutions and progressively increases the penalties for constraint violations. The algorithm's heterogeneous parameter space, including variable-size pools of parameterized neighborhood operators, is calibrated using a data-driven learning procedure that combines random exploration with random-forest-based Bayesian optimization. Computational experiments on 1,000 benchmark instances demonstrate that the proposed approach outperforms state-of-the-art guillotine algorithms on medium and highly heterogeneous instances. Furthermore, experiments on benchmark instances incorporating practical loading constraints indicate that the method accommodates these constraints more effectively than previous algorithms. 
\end{abstract}


\maketitle

\section{Introduction} 

Efficient utilization of transportation capacity is a major challenge in modern logistics, where increasing freight volumes, rising transportation costs, and growing environmental concerns create strong incentives to improve the efficiency of cargo handling and transportation. 
In 2025, approximately 13.3 billion tonnes of goods were transported by road in the European Union, corresponding to 1,886 billion tonne-kilometers \citep{Eurostat2026}. Given the scale of these operations, even modest improvements in transportation efficiency can yield substantial economic and environmental benefits.
An important source of inefficiency is the underutilization of truck capacity, often caused by the heterogeneous dimensions and weights of transported goods. 
\medskip

\noindent
The \emph{three-dimensional container loading problem} concerns the optimal arrangement of a set of items within one or more containers, subject to geometric, weight, and practical loading constraints. Its objective is typically to maximize container space utilization or minimize the number of containers required to transport a given shipment. In practice, however, the problem is considerably more complex than simply maximizing occupied volume. Constraints related to item orientation, weight distribution, load stability, stacking strength, and unloading sequences must also be considered to ensure that loading plans are both efficient and operationally feasible.
\medskip

\noindent
\emph{Guillotine cutting patterns} can be advantageous in real-life container loading problems because they make the packing arrangement easier to construct, manage, and execute in practice. 
Guillotine cutting patterns are arrangements of rectangular items within a 3D container where cuts are performed along planes perpendicular to an axis, dividing the container into smaller rectangular sections without intersecting previously placed items.
Their main advantage is that they impose a structured way of dividing the available container space:
(a) Boxes are arranged in regular layers or blocks.
(b) Loading and unloading become more predictable.
(c) The packing arrangement is easier for warehouse operators to understand.
(d) It is easier to translate the mathematical solution into actual loading instructions.
\medskip

\noindent
The potential benefits of improved loading strategies are significant. For example, \citet{gajda2022}, studying a real-world container loading problem in collaboration with a logistics company, reported an average improvement in cargo value of 7.7\% compared with existing loading decisions, increasing to 22.4\% when instances involving violations of weight limits were excluded. Their proposed approach was also estimated to generate annual savings of approximately 1 million euros and reduce CO$_2$ emissions by around 1,000 tonnes. These results demonstrate that improved loading decisions can have a measurable impact beyond the immediate packing operation, affecting transportation costs, resource consumption, and environmental sustainability.
\medskip

\noindent
Consequently, developing effective methods for solving the container loading problem is important both from an optimization perspective and for practical applications in freight transportation. By making better use of existing container capacity, fewer containers and associated vehicle movements may be required to transport the same quantity of goods, reducing costs, fuel consumption, and emissions. 
\medskip

\noindent
The main \textbf{contributions} of this work are:
\begin{itemize}
\item We formulate a guillotine-constrained \emph{Single Container Loading Problem} incorporating a comprehensive set of practical loading constraints, including support, orientation, priority, positioning, stacking, weight, and load balancing. All constraints are formally defined in a mathematical model in the appendix.
\item We develop a block-based \emph{Adaptive Large Neighborhood Search} (ALNS) operating on a guillotine-tree representation, featuring specialized destroy and repair operators. To the best of our knowledge, this is the first LNS algorithm for three-dimensional container loading that can efficiently modify large parts of a solution while retaining well-packed substructures.
\item The algorithm temporarily accepts infeasible solutions and progressively increases penalties for constraint violations. This reduces the risk of restricting the search too early to a potentially narrow feasible region.
\item We use a data-driven multi-fidelity procedure for algorithm configuration.
\end{itemize}
Extensive computational experiments on 1,000 benchmark instances demonstrate that the proposed approach consistently outperforms existing guillotine-based methods on medium and highly heterogeneous instances, while establishing new best-known results for instances with practical loading constraints.
The algorithm demonstrates that incorporating practical loading requirements does not necessarily require a substantial sacrifice in packing efficiency.
Furthermore, the results demonstrate that full-support requirements can be accommodated with only a marginal reduction in volume utilization, highlighting the effectiveness of the proposed approach in addressing practically relevant container loading scenarios.
\medskip

\noindent
The paper is \textbf{organized} as follows:
In Section~\ref{ss:literature}, we give a literature review of container loading problems with special focus on practical loading constraints and efficient solution methods.
In Section~\ref{ss:problem_description}, we give a detailed description of the Single Container Loading Problem with practical constraints. The constraints are informally described in words, while a detailed mathematical description is provided in the appendix.
Section~\ref{ss:methodology} describes the block-building approach and the ALNS framework. Furthermore, it describes how the search process is improved by allowing intermediate infeasible solutions.
Finally, Section~\ref{ss:experiments} describes the experimental setup and reports detailed results for datasets from the literature. The paper is concluded with Section~\ref{ss:conclusion}.

\section{Literature Review}\label{ss:literature}
In the following, we give an overview of the most relevant papers for the present work.
The review is split into subsections on general container loading problems, practical loading constraints, heuristic
approaches for packing problems, and adaptive large neighborhood search.

\subsection{Container Loading Problems}
In container loading problems (CLPs), the goal is to determine how rectangular boxes should be packed into one or more rectangular containers in order to optimize criteria such as volume utilization, total cargo value, or the number of containers used. Depending on the application, a container may represent a shipping container, the loading space of a truck, or a height-constrained pallet \citep{Bortfeldt2013}. Most classical CLP formulations require every box to lie entirely within a container, prevent boxes from overlapping, and restrict placements to orthogonal orientations parallel to the container walls \citep{Zhao2016}.
\medskip

\noindent
CLP variants are usually classified according to the typology of \citet{Waescher2007}, which refines the earlier classification of \citet{Dyckhoff1990}.
 Output-maximization problems load the most valuable subset of boxes into a fixed set of containers. Their single-container cases are the Single Large Object Placement Problem (SLOPP) for weakly heterogeneous cargo and the Single Knapsack Problem (SKP) for highly heterogeneous cargo. Input-minimization problems instead pack all boxes into as few or as cheap containers as possible or, in the Open Dimension Problem, minimize a variable container length. The present study addresses the single-container output-maximization case.
 \medskip

\noindent 
Even restricted CLP variants generalize strongly NP-hard packing problems. Exact approaches based on mixed-integer programming, constraint programming, and tree search are therefore limited to relatively small or structurally favorable instances \citep{Chen1995, Padberg2000, Martello1998, Fekete2007, Junqueira2012, Kurpel2019, doNascimento2021}. Consequently, heuristics and metaheuristics are the predominant solution approaches for realistically sized instances, particularly when several practical loading requirements must be considered simultaneously \citep{Bortfeldt2013, Zhao2016}.
\medskip

\noindent
Computational studies commonly use the 1,500 instances introduced by \citet{Bischoff1995} and \citet{Davies1999}, referred to as BR1--BR15. These instances range from weakly to highly heterogeneous cargo and include restrictions on the allowed orientations of the box types.

\subsection{Practical Loading Constraints}
One of the greatest challenges in transferring academic container loading algorithms to practical settings is their lack of support for real-world constraints. Building on \citet{Bischoff1995}, \citet{Bortfeldt2013} classify these requirements into container-, item-, cargo-, positioning-, and load-related constraints. Orientation and support constraints are considered frequently, but few studies address several constraints simultaneously \citep{Bortfeldt2013, Zhao2016}.
\medskip

\noindent
Support constraints approximate vertical stability through geometric criteria such as full support from below, a minimum support fraction, or support beneath the center of gravity. These criteria do not guarantee mechanical equilibrium \citep{Silva2003}, which has motivated static-equilibrium formulations \citep{GalraoRamos2016}, while dynamic stability during transport is mostly approximated by geometric indicators \citep{Bischoff1995, GalraoRamos2015}. Stacking constraints reflect limited load-bearing strength or compatibility and are modeled through fragile boxes, forbidden combinations, stack-height limits, or pressure bounds \citep{Gendreau2006, Junqueira2012}, or through contact surfaces and orientation-dependent strength \citep{Bischoff2006, Alonso2014}. Since each placement affects both the stability and the remaining load-bearing capacity of the boxes beneath it, stacking and support interact closely.
\medskip

\noindent
Weight-related constraints include total weight limits and the distribution of the cargo weight, which early work improved by post-processing \citep{Davies1999}. In road transport, legal limits on individual axle loads are imposed. These loads depend on the weights and longitudinal positions of all boxes. \citet{Lim2013} address axle-weight limits by combining Greedy Randomized Adaptive Search Procedure (GRASP)-based wall building with integer programming, and \citet{Ramos2018} integrate load distribution diagrams, weight limits, and static stability into a biased random-key genetic algorithm. Most subsequent work on axle-load restrictions has appeared in integrated routing-and-loading problems \citep{Pollaris2014}, where neglecting them can lead to infeasible route plans \citep{Pollaris2014a} and the constraint must be verified after every placement \citep{Krebs2021}. Unlike support and stacking, which are local conditions, axle loads depend on the entire load and can therefore conflict with priority- and positioning-driven placement decisions.
\medskip

\noindent
Priorities determine which boxes are loaded when not all cargo fits, either as absolute precedence or as relative values \citep{Bischoff1995}, and have been integrated into block-based tree search and partial beam search \citep{Ren2011, Wang2013}. Positioning constraints restrict the absolute or relative locations of boxes, for example to group cargo, separate incompatible goods, or place designated boxes near the door \citep{Bortfeldt2013}. In multi-drop settings, they typically take the form of last-in-first-out requirements \citep{Gendreau2006, Iori2010}. Because strict enforcement can substantially reduce space utilization, recent work treats selected requirements as soft constraints \citep{gajda2022, Filella2022}. \citet{gajda2022} are among the few to consider customer priorities, load balancing, stability, stacking, positioning, and soft multi-drop requirements jointly on real truck-loading instances, using a randomized constructive heuristic.

\subsection{Heuristic Approaches for Packing Problems} 
Most heuristics for the container loading problem combine a placement procedure with a search over box orders, box selections, or packing structures \citep{Zhao2016}. Common construction principles are wall building \citep{George1980, Pisinger2002}, stack building \citep{Gehring1997}, and block building \citep{Eley2002, Fanslau2010}, with free space represented by maximal spaces \citep{Parreno2008} or by corner and extreme points \citep{Martello1998, Crainic2008}. Tree and beam search \citep{Fanslau2010, Zhu2012, Araya2014, Araya2017}, genetic algorithms \citep{Bortfeldt2001, Goncalves2012}, and GRASP \citep{Moura2005, Parreno2008} exhibit good performance on the BR instances \citep{Bischoff1995, Davies1999}, which involve only orientation and, optionally, full-support constraints.
\medskip

\noindent
Neighborhood search for the CLP follows two main designs. The first operates on an encoded solution, usually a box sequence, which a placement procedure decodes into a packing. Examples include parallel tabu search \citep{Bortfeldt2003}, hybrid simulated annealing and tabu search \citep{Mack2004}, swap-based search under support, weight-limit, and weight-distribution constraints \citep{Liu2011}, and sequence-based local search with a specialized loader for a constrained multi-container problem \citep{Ceschia2010}. Such encodings simplify the definition of moves and delegate constraint handling to the decoder, but each move may require a substantial reconstruction of the packing.
\medskip

\noindent
The second design modifies the packing directly by removing and reinserting boxes or larger structures. \citet{Moura2005} rebuild the tail of a loading sequence within GRASP, and \citet{Parreno2010} reduce layers, insert columns or boxes, and empty and refill regions within a variable neighborhood search whose shaking step, a CLP-specific form of destroy and repair, removes 10--30\% of the packed boxes. \citet{Safak2023} apply Large Neighborhood Search (LNS) to a CLP with orientation, stacking, separation, weight-limit, priority, and stability constraints, perturbing the box order and rotations of the incumbent before reconstructing the packing. \citet{Li2021} embed adaptive LNS (ALNS) \citep{Ropke2006} in a hybrid algorithm for heterogeneous multi-container loading with weight limits, but their destroy and repair operators mainly address container selection, while the packing is produced by an embedded heuristic. A similar separation between search and feasibility evaluation exists in bin-packing and routing-and-loading problems, where neighborhoods modify box-to-bin assignments or routes, and a packing procedure subsequently determines whether the resulting loading configuration is feasible \citep{Lodi2002, Crainic2009, Gendreau2006, Pollaris2014, Krebs2021}.
\medskip

\noindent
For two-dimensional guillotine problems, ruin and recreate has been applied to tree representations of cutting patterns. \citet{Dusberger2015} remove subtrees of a cutting tree for the 3-staged cutting stock problem and rebuild the pattern using dynamic programming and construction heuristics. \citet{Gardeyn2022} remove item and structure nodes from guillotine trees for the bin packing problem and greedily reinsert items, working mostly with incomplete solutions under a decreasing bin-area limit.
\medskip

\noindent
These observations suggest that neighborhood-search frameworks are particularly attractive for practical CLPs, as they permit the exploration of alternative box selections and placements while delegating complex feasibility checks to specialized packing procedures. Among such frameworks, ALNS has proven especially successful in combinatorial optimization problems with rich constraints.

\subsection{Adaptive Large Neighborhood Search} \label{ssec:ALNS}
In large neighborhood search, parts of a solution are repeatedly destroyed and repaired \citep{Shaw1998}, which is closely related to the ruin and recreate principle \citep{Schrimpf2000}. 
Adaptive large neighborhood search extends this framework by using multiple destroy and repair operators and adapting their selection probabilities based on their observed performance \citep{Ropke2006}.
The operators are typically selected according to an adaptive scoring mechanism, often implemented as a roulette-wheel scheme in which selection probabilities depend on the operators' past performance during the search.
The resulting candidate solutions are accepted according to a chosen acceptance criterion, such as simulated annealing \citep{Santini2018}. ALNS has become a standard metaheuristic for routing and scheduling problems \citep{Voigt2025, Pisinger2019} and can handle problem-specific constraints within the repair operators. The survey by \citet{WindrasMara2022} gives an overview of the broad range of applications of ALNS. Empirical analyses indicate that the effectiveness of ALNS depends strongly on the design of the destroy and repair operators, which must exploit problem-specific structure while maintaining sufficient diversification \citep{Voigt2025, Turkes2021}.

\section{The Guillotine Container Loading Problem with Practical Constraints}\label{ss:problem_description}
In this section we give a definition of the studied guillotine container loading problem as well as all practical constraints. A more rigorous mathematical formulation can be found in Appendix~\ref{ss:formal}.

\subsection{The Single Container Loading Problem}
In the \emph{Single Container Loading Problem} (SCLP), the objective is to orthogonally pack a subset of boxes into a container so as to maximize the total packed volume. Let \(B=\{1,\dots, n\}\), where \(n \in \mathbb{Z}_{>0}\), denote the set of available boxes. Each box \(b \in B \) has dimensions \((l_b,w_b,h_b) \in \mathbb{Z}^3_{>0}\) and may be placed in one of six orthogonal orientations obtained by permuting these dimensions.  We consider a fixed Cartesian coordinate system whose origin is located at the lower-front-left corner of the container. The positive \(x\)-, \(y\)-, and \(z\)-axes correspond to the container length, width, and height, respectively. Let \((L, W, H)\) be the length, width, and height of the container. The container door is located at \(x=L\). For each packed box \(b\), let \((x_b,y_b,z_b)\in \mathbb{Z}^3_{\geq 0}\) denote the coordinates of its lower-front-left corner, and let \((\hat{x}_b,\hat{y}_b,\hat{z}_b)\) denote its dimensions in the selected orientation. All packed boxes must lie entirely within the container. Thus, every packed box \(b\) must satisfy 
\[  x_b, y_b, z_b \geq 0, \qquad x_b+\hat x_b \le L,\qquad y_b+\hat y_b \le W,\qquad z_b+\hat z_b \le H. \] 
Moreover, for every pair of packed boxes \(b \neq c\), their interiors must be disjoint, i.e., 
\[ x_b+\hat{x}_b \le x_c \;\vee\; x_c+\hat{x}_c \le x_b \;\vee\; y_b+\hat{y}_b \le y_c \;\vee\; y_c+\hat{y}_c \le y_b \;\vee\; z_b+\hat{z}_b \le z_c \;\vee\; z_c+\hat{z}_c \le z_b. \]
The objective is to maximize the total packed volume \[ \sum_{b \in B : b \text{ is packed}} l_b w_b h_b.\] 
\medskip

\noindent
Rather than considering individual boxes, boxes with identical dimensions and practical-constraint properties can be grouped into box types, with the quantity of each box type specified explicitly. The number of box types in an instance is a measure of its heterogeneity. A larger number of box types corresponds to a higher degree of heterogeneity.

\subsection{The Guillotine Container Loading Problem}
Let \[ \mathcal Q=[\underline{x},\overline{x}] \times[\underline{y},\overline{y}] \times[\underline{z},\overline{z}] \subseteq [0,L] \times[0,W] \times[0,H]\] be an axis-aligned cuboidal region containing a subset \(\mathcal S\) of packed boxes.
 An axis-aligned cut of \(\mathcal Q\) is defined by a direction \(d\in\{x,y,z\}\) and a cut coordinate \(\kappa\) strictly between the corresponding bounds of \(\mathcal Q\). The cut must not intersect the interior of any box in \(\mathcal S\). For example, if \(d=x\), every \(b\in \mathcal S\) must satisfy \( x_b+\hat{x}_b\leq \kappa\) or \(x_b\geq \kappa.\) An axis-aligned cut is called a \emph{valid guillotine cut} if there is at least one box on each side of the cut.
\medskip

\noindent
A pair \((\mathcal Q,\mathcal S)\) is called \emph{guillotine separable} if either \( |\mathcal S|\leq 1 \) or there exists a valid guillotine cut which divides \(\mathcal Q\) into two axis-aligned subregions and induces a partition of \(\mathcal S\) into the corresponding two non-empty box sets such that both resulting subregion--subset pairs are guillotine separable. 
\medskip

\noindent
In the \emph{Guillotine Container Loading Problem} (GCLP), the objective is to maximize the volume of the packed boxes subject to the constraints that all boxes are placed entirely within the container, packed orthogonally, pairwise non-overlapping, and arranged in a guillotine-separable packing. In particular, the packed container \[ ( [0,L] \times[0,W] \times[0,H], \{b \in B : b \text{ is packed}\}) \] must be guillotine separable.

\subsection{Further Practical Constraints}
Considering only these geometric requirements and maximizing volume utilization generally does not yield solutions that are suitable for practical applications. 
Therefore, additional practical constraints must be incorporated to enforce relevant real-world loading requirements. In this work, we implement the constraints proposed by \citet{FernandesSilva2020} and extend them to accommodate a broader range of practical loading considerations.
\medskip

\noindent
The following practical constraints are considered.

\begin{figure}
\centering \includegraphics[width=0.8\linewidth]{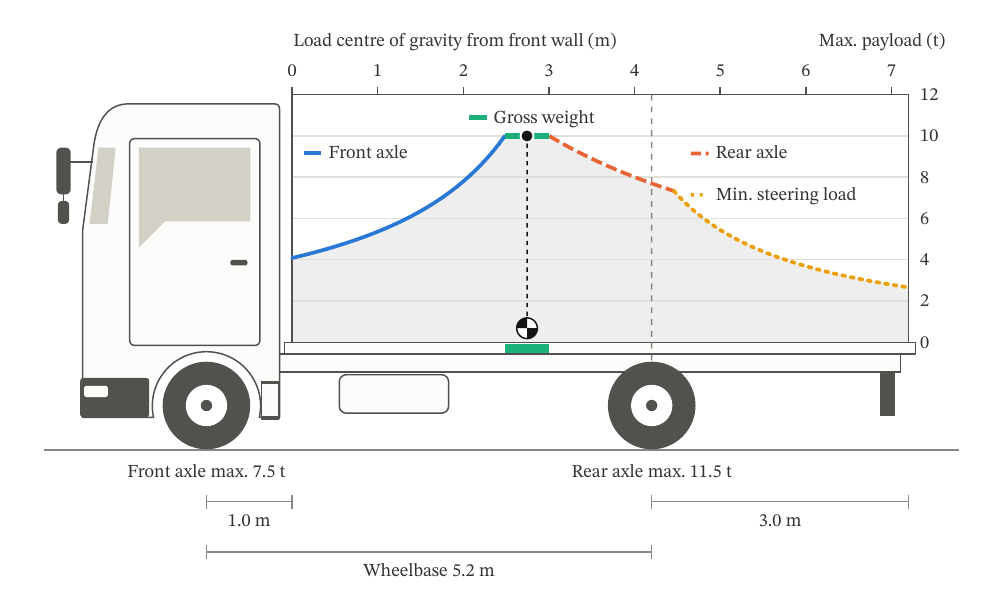} 
\caption{Load distribution diagram of a two-axle truck (side view). The curve is computed from $[\underline X(M_c),\overline X(M_c)]$ and capped at the gross-vehicle-weight limit. Illustrative values, not a specific vehicle: unladen axle loads 4.2/3.8\,t, gross vehicle weight 18\,t, $\psi_{\mathrm{steer}}=0.25$; dimensions and axle limits as shown. Drawn with Python code that Claude Opus 5.5 \citep{anthropic2026claude} wrote and executed, based on the authors' description and formulas. Refined through iterative prompting and checked for correctness by the authors.}
\label{fig:load-distribution-diagram}
\end{figure}

\begin{figure}
\centering 
\includegraphics[width=0.7\linewidth]{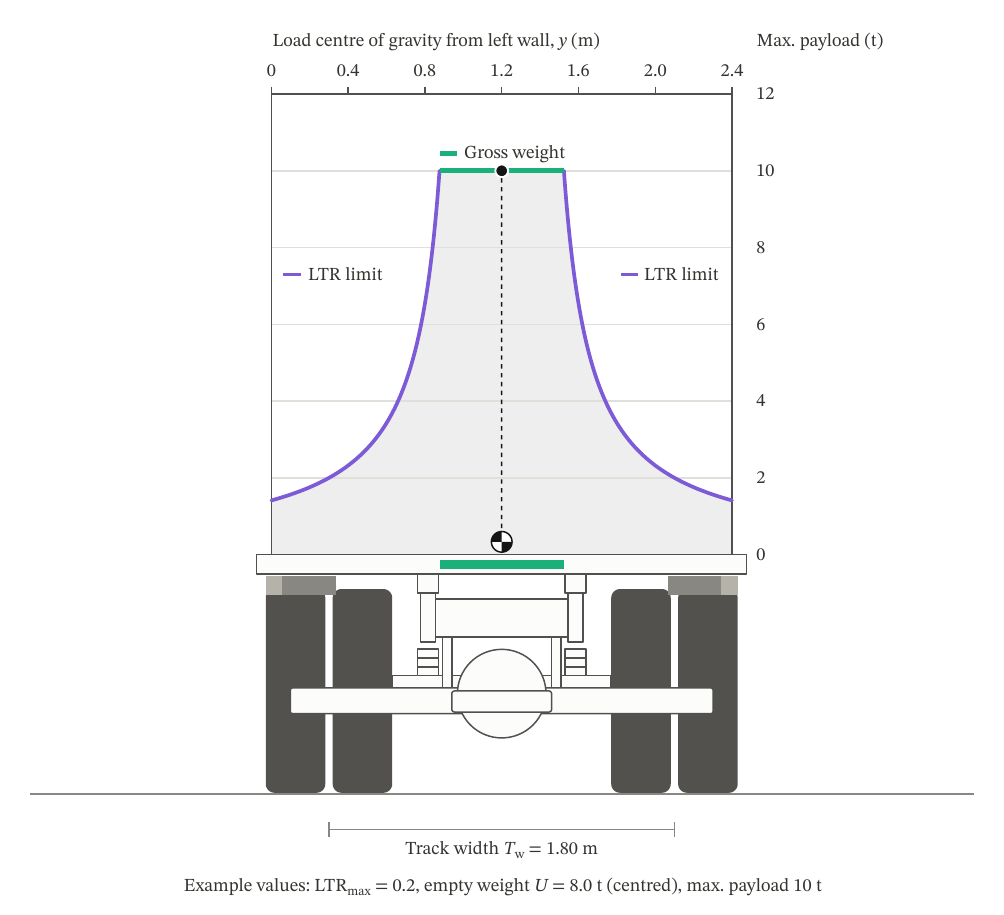} 
 \caption{Lateral load distribution diagram of a truck (rear view). The curve is computed from $[\underline Y(M_c),\overline Y(M_c)]$ and capped at the maximum payload. Same illustrative vehicle as Figure~\ref{fig:load-distribution-diagram} ($U=8.0$\,t, maximum payload 10\,t), with $\mathrm{LTR}_{\max}=0.2$, $T_w=1.80$\,m, and $W=2.40$\,m. Drawn with Python code that Claude Opus 5.5 \citep{anthropic2026claude} wrote and executed, based on the authors' description and formulas. Refined through iterative prompting and checked for correctness by the authors.}
\label{fig:lateral-load-diagram}
\end{figure}

\begin{description} 
\item[Orientations] Each box has a specified set of admissible orthogonal orientations. A packed box may be placed only in an admissible orientation.

\item[Support] The support constraint ensures that every packed box is sufficiently supported by the container floor or by boxes beneath it. A common constraint is the full-support constraint which requires every box to be fully supported on its entire lower surface.  However, this is  often unnecessarily restrictive in practice, as discussed by \citet{Fanslau2010}. Therefore, we adopt a support model based on a minimum support fraction \(\sigma_{\min} \in [0,1]\), which specifies the minimum fraction of a box's bottom area that must be supported. Furthermore, a support gap allows a lower box to contribute support even if its upper surface lies slightly below the bottom surface of the supported box.

\item[Maximum weight] The maximum-weight constraint ensures that the maximum permissible payload of the container is not exceeded. Let \(m_b \in \mathbb{R}_{>0}\) be the weight of box \(b\) and \(M_{\max}\in \mathbb{R}_{>0}\) the maximum weight allowed in the container. The sum of the weights of all packed boxes must not exceed the container's weight capacity, i.e., \( \sum_{b \in B : b \text{ is packed}} m_{b} \leq M_{\max}.\)

\item[Axle loads] Axle-load constraints ensure that the distribution of weight inside the
container remains compatible with the operational limits of the vehicle.
Excessive loading of axles may violate legal regulations. Following common
practice, axle-load requirements can be expressed in terms of admissible
cargo center-of-gravity (COG) locations. The longitudinal distribution of the cargo weight must satisfy the maximum front- and rear-axle loads and the minimum loads required on the steering and driving axles. See Figure~\ref{fig:load-distribution-diagram} for an axle-load distribution diagram, which shows the maximum permissible cargo weight depending on the position of the center of gravity.

\item[Lateral weight transfer] The transverse distribution of the cargo weight must be such that the maximum load-transfer ratio is not exceeded. Consequently, the maximum admissible cargo weight depends on the lateral position of the center of gravity. See Figure~\ref{fig:lateral-load-diagram} for a lateral load distribution diagram.

\item[Priorities] Priorities represent the relative importance of loading particular boxes into the container. Each box \(b\) is assigned a priority level \(p_b \in \{1, \dots, P\}\). All boxes belonging to the highest priority level \(P\) must be packed. For the remaining priority levels, packed volume is maximized lexicographically, so that improving the packed volume at a higher priority level always takes precedence over any improvement at a lower priority level. Accordingly, the optimization objective is defined as the lexicographically ordered tuple of packed volumes associated with each priority level \((V_P, V_{P-1}, \dots, V_1),\) where \(V_p \coloneqq \sum_{b \in B, p_b = p, b \text{ is packed}} l_bw_bh_b\) denotes the total packed volume of boxes assigned to priority level \(p\).

\item[Stacking] Stacking constraints restrict which boxes may be placed directly on top of other boxes. Certain ordered pairs of boxes may be prohibited from being stacked directly on top of one another. For instance, this constraint can be used to represent fragile cargo by allowing only other fragile boxes to be placed on top of fragile boxes, while strictly fragile boxes are not allowed to have any other boxes placed above them.

\item[Positioning] Positioning constraints specify precedence relations between boxes. Such constraints are commonly used to enforce loading and unloading requirements or to ensure that certain cargo is placed above or below other cargo. Prescribed relations between boxes may require certain packed boxes to be at least as close to the container door or ceiling as other packed boxes. Box \(c\) is at least as close to the door as box \(b\), when 
\( x_b+\hat{x}_b \le x_c+\hat{x}_c \)
and at least as close to the ceiling, when
\( z_b+\hat{z}_b \le z_c+\hat{z}_c. \)
\end{description}

A feasible solution is a selected and positioned subset of boxes satisfying all applicable geometric and practical constraints. Among all feasible solutions, the objective is to maximize the packed volumes lexicographically by priority level. Table~\ref{tab:constraints_comparison} presents a comparison between the loading constraints considered in \citet{FernandesSilva2020} and those incorporated into the proposed ALNS framework. 

\begin{table}[ht] 
\centering \small
\caption{Comparison of addressed loading constraints and objectives} 
\begin{tabular}{p{5cm}p{6.2cm}} 
\hline 
\textbf{\citet{FernandesSilva2020}} & \textbf{ALNS} \\ 
\hline 
Orientations & Orientations \\[0.2cm]
Full support & Support fraction and support gap \\ [0.2cm]
Weight limit & Weight limit \\[0.2cm]
Axle-load limits & Axle-load limits and lateral weight-transfer limit\\ [0.2cm]
Two priority levels; boxes with the highest priority must be packed & Multiple priority levels; all highest-priority boxes are mandatory, and packed volume is maximized lexicographically over priority levels \\ [0.2cm]
Fragile boxes & Forbidden stacking pairs \\ [0.2cm]
Some boxes must be placed closest to the door & Box pairs requiring one box to be placed at least as close to the door as the other\\ [0.2cm]
Wall-building layouts & Guillotine-separable packings\\
\hline 
\end{tabular} 
\label{tab:constraints_comparison} 
\end{table}

\section{Solution Methodology}\label{ss:methodology}
In this section, we present the proposed ALNS framework. To improve efficiency, blocks are first generated in a preprocessing phase, making it possible to use larger structural units in the ALNS search. Furthermore, the ALNS framework allows intermediate infeasible solutions to enhance the search.

\subsection{Block-Building Procedure}
The blocks are built before the ALNS algorithm starts and are used by the repair operators to pack regions.
\medskip

\noindent
A block consists of one or multiple oriented boxes arranged relative to one another such that no constraints are violated internally, i.e., sufficient support is provided and orientation, positioning, and stacking constraints are satisfied. The block building follows the procedure by \citet{Fanslau2010}.  Each box is a block in each allowed rotation and blocks with multiple boxes can be constructed by iteratively combining two blocks along one of the three axes. A newly generated block is retained if it satisfies all constraints, uses no more copies of any box type than are available, and achieves a volume utilization of at least \(98\%\). The generation process terminates when either no additional feasible blocks can be built or a predefined maximum number of blocks has been reached.
\medskip

\noindent
However, this process can generate many blocks that are identical or nearly identical with respect to the resulting packing decisions, for example, blocks corresponding to symmetric arrangements of the same boxes. Hence, a de-duplication procedure is applied. In the unconstrained setting, each block is represented by a signature consisting of its bounding-box dimensions and the number of boxes of each type it contains. For each block signature, only one representative block is kept. When practical constraints such as support requirements or stacking constraints are present, the de-duplication signature is extended by a horizontal bottom and top grid that records for each cell how much of the surface is approximately covered by each box type. This allows geometrically distinct blocks to be retained whenever they differ in their support behavior or in the box types exposed for future stacking decisions.

\subsection{ALNS Framework}
The ALNS framework uses simulated annealing as an acceptance criterion. Its overall procedure for a maximization problem is summarized in Algorithm~\ref{alg:ALNS_Overview}.

\begin{algorithm}[t]
\caption{ALNS}
\hspace*{\algorithmicindent} \textbf{Input:} objective function $\operatorname{obj}$, set of operators and destroy-repair operator pairs $\Omega$ with initial weights\\ 
 \hspace*{\algorithmicindent} \textbf{Output:} best feasible packing $\Pi^*$
 \hrule
\begin{algorithmic}
\State Current packing $\Pi \gets$ empty packing
\If{$\Pi$ is feasible}  $ \Pi^* \gets \Pi$
\Else $\; \Pi^* \gets \textsc{None}$
\EndIf
\While{Time limit not reached}
    \State Select operator or destroy-repair operator pair $\hat{o} \in \Omega$
     \State $\Pi' \gets \hat{o}(\Pi)$ 
      \If {$\operatorname{obj}(\Pi')$ accepted by simulated annealing}  $ \Pi \gets  \Pi'$
      \EndIf
      \If{$\Pi'$ is feasible \textbf{and} $\operatorname{obj}(\Pi') > \operatorname{obj}(\Pi^*)$} $\Pi^* \gets \Pi'$
      \EndIf
      \State Update weights of the selected operators
\EndWhile
\State \Return $\Pi^*$
\end{algorithmic}
\label{alg:ALNS_Overview}
\end{algorithm}
\medskip

\noindent
At the beginning of each run, the current packing is initialized as empty, and all operators are assigned identical weights. In every ALNS iteration, an operator is selected using roulette-wheel selection, where the probability of choosing operator \(o\) is proportional to its current weight \(\omega_o\), \(\mathbb{P}(o) = \omega_o/\sum_{o'} \omega_{o'}.\) If a destroy operator is chosen, a repair operator must subsequently be chosen. The repair operator is selected independently according to the same roulette-wheel mechanism among all available repair operators. This yields a destroy-repair operator pair.
\medskip

\noindent
Then, the packing is modified by the selected operators and scored 
using the objective function. Afterwards, the simulated annealing acceptance criterion is applied and the packing is accepted, i.e., the new packing becomes the current packing, or rejected, i.e., the new packing is discarded.
\medskip

\noindent
The weights of the applied operators are updated according to the outcome of the iteration. In particular, the update distinguishes between four outcomes: the candidate improves the current solution, is accepted with the same score as the current solution, is accepted with a worse score than the current solution, or is rejected.
\medskip

\noindent
Finally, if the new packing has a higher objective value than the best packing found so far, the best packing is updated accordingly.

\subsection{Neighborhood Operators}
\begin{figure}
\centering \includegraphics[width=0.9\linewidth]{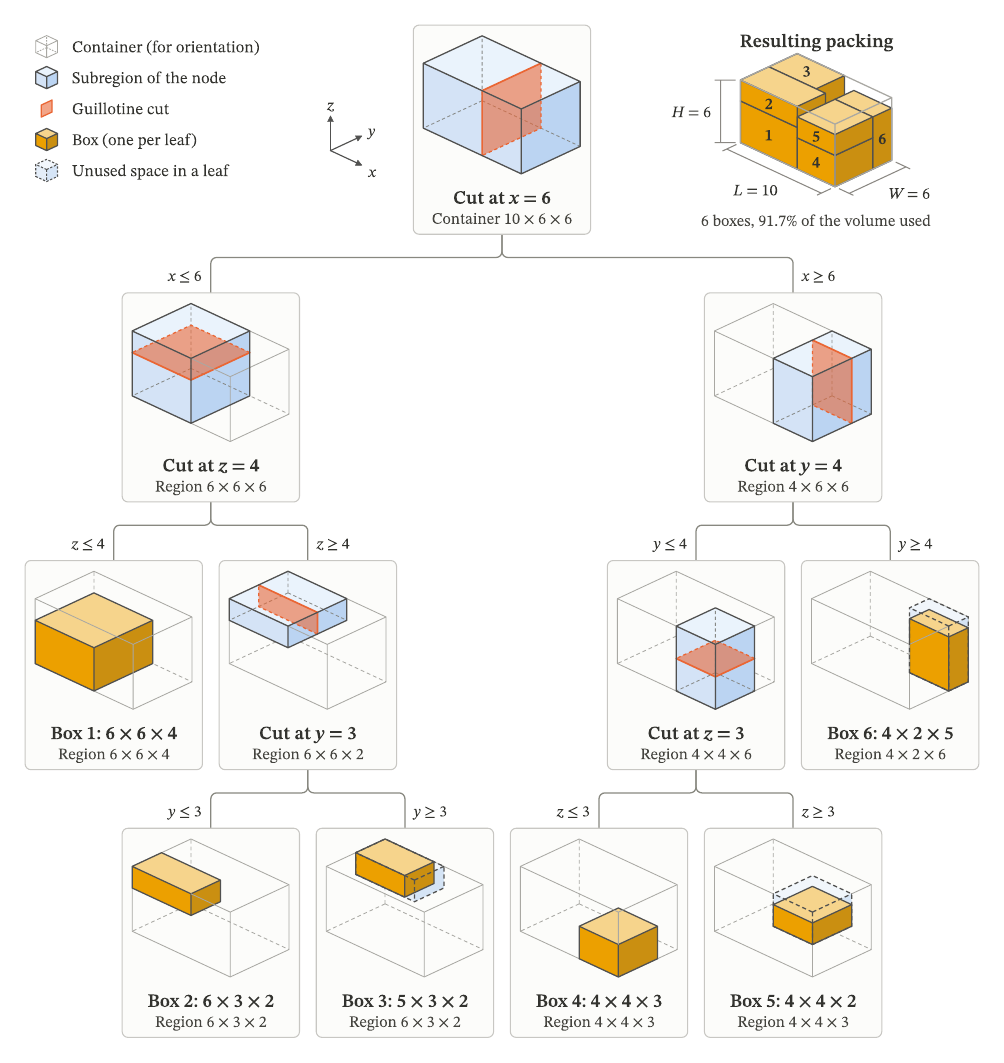} 
 \caption{Guillotine cutting tree of an example packing: the packing and its cutting tree, with internal nodes as cuts and leaves as items. Generated as TikZ code by Claude Opus 5.5 \citep{anthropic2026claude} from the authors' description of the tree structure. Refined through iterative prompting and checked for correctness by the authors.}
\label{fig:guillotine-tree}
\end{figure}

The neighborhood operators are defined on a guillotine tree, a binary tree structure induced by a guillotine cutting pattern. Each node represents a subregion of the container, with the root corresponding to the entire container. Whenever a guillotine cut is applied to a region, the corresponding node is split into two child nodes representing the resulting subregions. The leaves of the tree represent regions containing exactly one box. See Figure~\ref{fig:guillotine-tree} for an example of a guillotine tree. This structure allows neighborhood operators to operate on geometric regions, instead of just rearranging sequences of boxes.

\subsubsection{Destroy Operators} 
A destroy operator chooses one or multiple regions from the guillotine tree and unpacks all boxes inside those regions. When multiple nodes are selected, ancestor-descendant relationships are forbidden, ensuring that the destroyed subtrees are pairwise disjoint. 

\begin{description}
    \item[General Destroy Operators] Candidate nodes may be selected uniformly at random,
 among a certain fraction of nodes with the lowest relative volume utilization,
 among a certain fraction of nodes with the most absolute unused volume,
 within a prescribed depth interval,
among nodes whose number of boxes is within a given range, or
among nodes within a prescribed interval of region volumes.

Each of these selection variants is treated as a separate operator and is selected according to its own operator weight (see Section~\ref{ssec:operatorweights}).

Furthermore, there is a so-called cut-moving operator, which first chooses a region with a cut through it, then unpacks all the boxes in this region, then moves the position of the cut and finally repairs the resulting new child subregions.

\item[Constraint-aware destroy operators]
The ALNS algorithm operates on both feasible and infeasible solutions (see Subsection~\ref{ssec:infeasible}). Accordingly, the constraint-aware destroy operators estimate, for each subtree, how much the  region corresponding to this subtree  violates the constraints and consequently select one or multiple regions among the regions with the highest amount of violation and destroy them.
\medskip

\noindent
For the maximum-weight constraint, regions are scored by weight per packed volume, targeting regions that consume a large share of the weight budget.
\medskip

\noindent
In the axle-load constraint-aware  destroy operator, for each subtree, the operator estimates the reduction in axle-load violation that would result from removing all boxes contained in the subtree. The score of a node equals the decrease in the distance of the longitudinal center of gravity to the feasible axle-weight interval, where the interval is recomputed for the reduced total weight after removal. Only improving candidates are retained, and the highest-scoring percentile forms the destroy pool from which one or more pairwise non-overlapping subtrees are selected.
\medskip

\noindent
For the stacking constraint, regions are scored by the number of stacking violations. For the positioning constraints, regions are scored by the number of positioning violations.

\item[Combining destroy operators]
The selection of a region can also be based on a combination of the aforementioned criteria. For instance, it is possible to select a region which is within a prescribed depth interval and with many stacking violations. This creates a new mixed destroy operator which also gets its own operator weight for the selection of the next operator.

\end{description}

\subsubsection{Repair Operators}
A repair operator is always used right after a destroy operator and packs boxes into the regions that have just been destroyed.
The regions can be repaired using the following operators.

\begin{description}[style=nextline]
    \item [Greedy heuristics]
    The greedy heuristics iteratively insert blocks according to a selected greedy criterion until no further feasible insertion is possible. The criteria are three-dimensional generalizations  of the guillotine greedy heuristics in \citet{Jylaenki2010}. They include variants in which the next block is chosen based on the best-volume-fit, best-short-side-fit, and best-long-side-fit rules. Furthermore, in each of these variants, the  free space can be split along the longer or shorter axis, along the axis with the larger or smaller leftover extent, or according to the minimum or maximum remaining area.
    \item[Best-greedy]
    The best-greedy repair executes all available greedy heuristics and retains the best solution obtained.
    \item [VCS-greedy] 
    The VCS-greedy uses the evaluation function proposed by \citet{Araya2017} to greedily select the next block to be placed. This evaluation function scores how well a block fits into a certain free space by a weighted product of the following quantities: an estimate of the volume wasted by placing a block, the number of boxes inside the block, the surface covered by other packed boxes at a small distance, and the volume of the block.
    Different weight assignments to these components yield different operators.
    \item [Look-ahead search]
    Instead of greedily placing the best block, the look-ahead search retains a certain number of the most promising partial solutions at each level and explores them to a maximum depth. Each resulting partial solution is completed using a greedy heuristic, and the decision leading to the best complete solution is chosen.
\end{description}

Rather than deterministically selecting the highest-scoring box or block, a blinking strategy can be applied, as adapted from \citet{Christiaens2020}. With a small probability, the second-best candidate is selected instead of the best one. Recursively applying the same probability allows the third-best candidate to be selected, and so forth.
\medskip

\noindent
During the repair phase, the set of candidate boxes can optionally be restricted using filters based on constraint properties, density, or a knapsack computation. For the positioning filters, only boxes that must be placed in front of or behind other boxes are considered for repacking. For the stacking filters, only boxes that must be placed below or above other boxes are considered. The weight filters restrict repacking to relatively light or heavy boxes, while the priority filter considers only boxes with the highest priority. Additional filters can be applied to boxes with relatively high or low density. Furthermore, a knapsack-based filter can be used, for which a weight-constrained knapsack problem is solved using the unpacked boxes and the remaining cargo weight capacity. Boxes may only be packed if they are selected in the knapsack solution.

\subsubsection{Tree Rotation Operators}
\begin{figure}
\centering \includegraphics[width=0.9\linewidth]{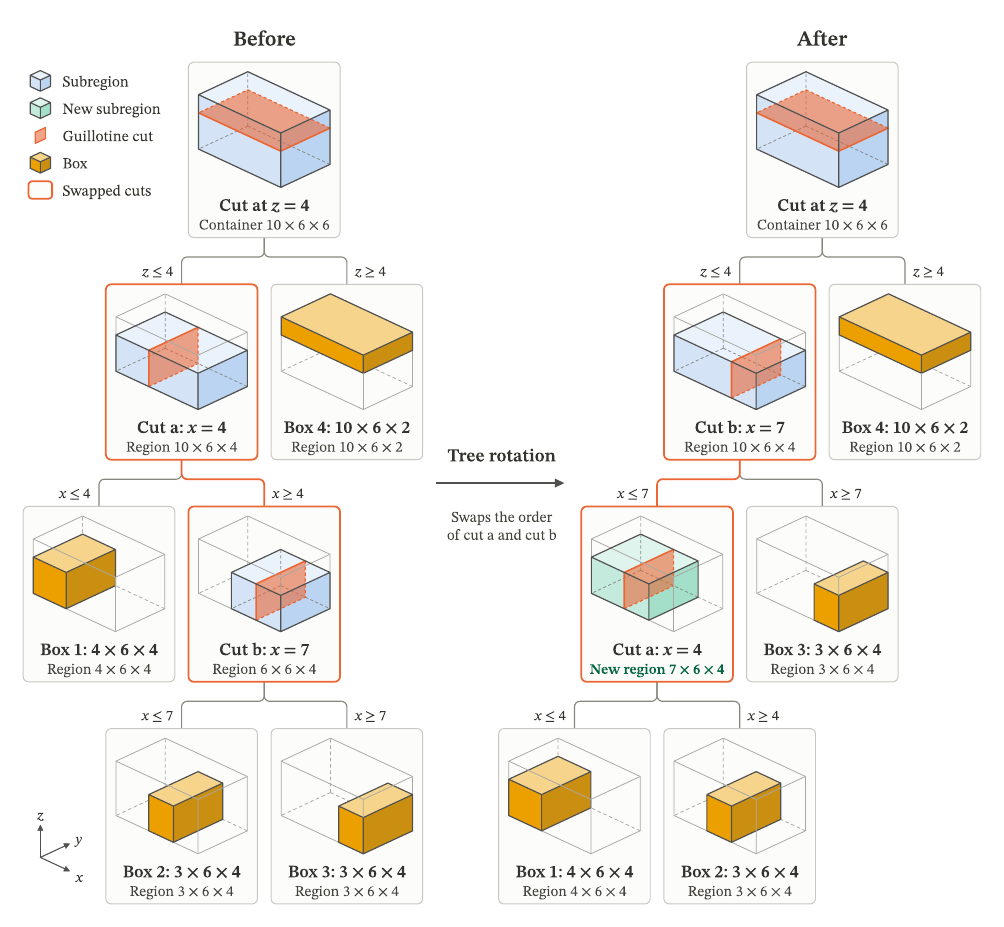} 
\caption{Tree rotation operator: the tree before (left) and after (right) a rotation. Generated as TikZ code by Claude Opus 5.5 \citep{anthropic2026claude} from the authors' description of the operator. Refined through iterative prompting and checked for correctness by the authors.}
\label{fig:tree-rotation-operator}
\end{figure}

The tree rotation operators first find two consecutive cuts in the tree whose cutting planes are perpendicular to the same coordinate axis. Then, the ordering of these two cuts is swapped in the tree. This creates new subregions such that the subsequent application of other operators may produce different outcomes. See Figure~\ref{fig:tree-rotation-operator} for a visualization of this operation.

\subsubsection{Mirror Operators}
The mirror operators take a region and mirror the packing within the region. This can yield different support, positioning, stacking, and axle-load properties.

\subsubsection{Swap Operators}
The swap operators consider two sibling nodes, i.e., two nodes sharing the same parent and therefore corresponding to subregions separated by a guillotine cut. The ordering of the two subregions along the cut is then exchanged. This can yield different support, positioning, stacking, and axle-load properties.

\subsection{Acceptance Criterion: Simulated Annealing}
Simulated annealing (SA) is used as the acceptance criterion within the ALNS framework. Let \(\Pi\) denote the current packing, \(\Pi'\) a candidate packing generated by an operator, and \(\operatorname{obj}(\cdot)\) the objective function to be maximized. Candidate packings that satisfy  \(\operatorname{obj}(\Pi') \geq \operatorname{obj}(\Pi)\), and thus have an objective value at least as good as that of the current solution,  are always accepted.
For a move with \(\operatorname{obj}(\Pi') < \operatorname{obj}(\Pi)\), the deterioration of the objective value is defined as \(\Delta := \operatorname{obj}(\Pi) - \operatorname{obj}(\Pi') > 0\). Such a move is accepted with probability \(\mathbb P(\text{accept}) = \exp\left(-{\Delta}/{T}\right),\) where \(T > 0\) denotes the current temperature. Consequently, larger deteriorations are accepted with smaller probability at any given point, and higher temperatures promote exploration by increasing the acceptance probability of moves that result in a worse objective value.
\medskip

\noindent
At the beginning, the temperature is set to a calibrated initial temperature \(T_0\). During the search, the temperature is reduced at fixed time intervals according to a geometric cooling schedule, \(T_{k+1} = \alpha T_k, \) where \(\alpha \in (0,1)\) denotes the cooling factor and \(k\) denotes the cooling step counter. The cooling factor is chosen such that the temperature decreases from \(T_0\) to a predefined final temperature over the total search runtime. As the temperature decreases, the search gradually shifts from exploration to exploitation, eventually approaching hill-climbing behavior.

\subsection{Updating Operator Weights}\label{ssec:operatorweights}
Following the acceptance decision, the weight associated with the selected operator \(o\) is adjusted based on the observed outcome.  Depending on how the objective value changed after the use of the operator and whether or not it is accepted by simulated annealing, the operator receives a reward

\[ \mathscr r(o)= 
\begin{cases} 
\mathscr r_{\text{imp}}, & \text{if } \operatorname{obj}(\Pi') > \operatorname{obj}(\Pi),\\[4pt]
\mathscr r_{\text{eq}}, & \text{if } \operatorname{obj}(\Pi') = \operatorname{obj}(\Pi),\\[4pt]
\mathscr r_{\text{acc}}, & \text{if  } \operatorname{obj}(\Pi') < \operatorname{obj}(\Pi) \text{ and $\Pi'$ is accepted by SA,}\\[4pt] 
\mathscr r_{\text{rej}}, & \text{if } \operatorname{obj}(\Pi') < \operatorname{obj}(\Pi) \text{ and $\Pi'$ is rejected by SA}, 
\end{cases} \]
where \(\mathscr r_{\text{imp}}, \mathscr r_{\text{eq}}, \mathscr r_{\text{acc}},\) and \(\mathscr r_{\text{rej}}\) are tuned constants.
Then, the operator weight \(\omega_o\) is updated according to 
\( \omega_o \gets (1-\rho)\omega_o + \rho \mathscr r(o),\)
where \(\rho \in (0,1)\) is the reaction factor controlling the responsiveness of the weights to newly observed rewards. For moves consisting of a destroy and a repair phase, the weights of both operators are updated.

\subsection{Allowing Intermediate Infeasible Solutions}
\label{ssec:infeasible}
For instances with practical constraints, restricting the search to feasible solutions can hinder exploration. Therefore, we allow infeasible solutions during the search, while constraint violations are increasingly penalized  as the search progresses. The objective function consists of a priority-weighted sum of the packed volume, normalized by the container volume, minus penalties for violations of stacking, positioning, and axle-load constraints, as defined by the scoring function \eqref{eq:priority-score}. Geometric feasibility, admissible orientations, support, and the container weight limit are enforced throughout the search. The priority weights \(\pi_p(\tau)\) depend on a search progression parameter \(\tau\).
At the beginning of the search (\(\tau=0\)), all priority levels receive equal importance, encouraging overall volume utilization (recall the definition of the priority levels in Section~\ref{ss:problem_description}). As the search progresses, the weights approach a near-lexicographic ordering that increasingly favors higher priority levels. The penalty terms are multiplied by ramp factors \(\tau^{e_{\mathrm{stack}}}\), \(\tau^{e_{\mathrm{pos}}}\), and \(\tau^{e_{\mathrm{axle}}}\), causing violations of the respective constraints to become progressively more important during the search. 

\begin{align} 
\operatorname{obj}_{\tau}(\Pi) &= \sum_{p=1}^{P} \pi_p(\tau) \frac{1}{LWH} {\sum_{b\in B:\, p_b=p, b \text{ is packed}} l_bw_bh_b}\label{eq:priority-score} \\[1mm]
&\quad -\tau^{e_{\mathrm{stack}}}\lambda_{\mathrm{stack}}C_{\mathrm{stack}} -\tau^{e_{\mathrm{pos}}}\lambda_{\mathrm{pos}}C_{\mathrm{pos}} -\tau^{e_{\mathrm{axle}}}\lambda_{\mathrm{axle}}C_{\mathrm{axle}}.  \notag
\end{align}

See Appendix~\ref{appendix:allow-infeasible} for further details on the objective function during the search.
\medskip

\noindent
To further ensure that good feasible solutions are found, the current packing is reset to the best feasible solution if no feasible solution has been found in the last \(20{,}000\) iterations. Furthermore, since packing all high-priority boxes is frequently the main obstacle to feasibility, the lexicographic sharpness parameter is multiplied by a factor of \(1.5\) every \(5\%\) of the total runtime whenever no feasible solution has been found. When a feasible solution is found, the sharpness parameter is reset to the base level.

\subsection{Efficient Feasibility Checks}
To increase the efficiency of feasibility evaluations, specialized data structures are introduced.

\subsubsection{Bitset-Based Block Availability Check}
To efficiently identify blocks that remain constructible from the currently available boxes, a bitset-based feasibility index is used. For each box type \(t\) and each possible remaining quantity \(\mathscr q\), a precomputed bitset stores all blocks requiring more than \(\mathscr q\) boxes of type \(t\). During packing, the set of blocks feasible with respect to the remaining boxes is obtained by starting from the bitset containing all blocks and successively removing the infeasible subsets according to the current remaining quantities. Consequently, determining the feasible candidate set reduces to a sequence of bitwise operations over machine words rather than explicit per-block checks.

\subsubsection{Support Index}
In order to check support feasibility efficiently, two balanced-tree support indices are maintained. The first stores the \(xy\)-footprints of packed boxes indexed by the \(z\)-coordinates of their top faces, while the second stores the footprints 
indexed by the \(z\)-coordinates of their bottom faces.  Support coverage is computed via rectangle-overlap operations between the footprint of a candidate placement and the supporting surfaces at the relevant height. Since queries are restricted to a narrow range of \(z\)-coordinates, only potentially relevant supports are considered. Moreover, when a destroy operation removes supporting boxes, the bottom-face index allows support feasibility to be rechecked only for boxes that are in the affected regions and whose bottom faces lie within the allowed support gap above the removed supports.

\section{Computational Experiments} \label{ss:experiments}
This section introduces the benchmark instances and experimental methodology, followed by parameter calibration and a detailed analysis of the computational results. We evaluate the proposed ALNS with respect to three questions. First, we examine which algorithmic components contribute most strongly to solution quality. Second, we assess the effect of runtime and support requirements. Third, we compare the proposed method with existing approaches on the original and extended BR benchmark instances.

\subsection{Experimental Setup and Benchmark Instances}
As benchmark instances, we use the BR dataset introduced by \citet{Bischoff1995} and \citet{Davies1999} and the extended version by \citet{FernandesSilva2020}. The latter is based on the weight-augmented BR instances of \citet{Ramos2018} and includes additional data for priority, positioning, and stacking constraints.
\medskip

\noindent
The BR instance classes BR1--BR10 exhibit  increasing levels of heterogeneity. While each BR1 instance contains only three distinct box types, each BR10 instance contains 50 distinct box types.
\medskip

\noindent
\Citet{FernandesSilva2020} evaluate the extended BR1--BR7 instances using five test cases, each representing a different combination of practical constraints. Test Case~1 considers orientation and support constraints. Test Case~2 additionally includes weight-limit and load-balancing constraints. Test Cases~3 and 4 further introduce priorities. Both test cases include the same constraints, but differ in the box types that must be fully loaded. In particular, all boxes belonging to the first half of the box types must be loaded in Test Case~3, whereas in Test Case~4 the second half of the box types have high priority. Finally, Test Case~5 combines orientation, support, weight-limit, load-balancing, priority, stacking, and positioning constraints. For this test case, stacking constraints impose fragile boxes, whereas strict stacking imposes strictly fragile boxes. In this work, we apply an analogous extension to the BR8--BR10 instances. Further, we call the variant with just orientation constraints Test Case~0. The constraints of Test Cases~0--5 are summarized in Table~\ref{tab:test-cases}. More details on the constraints can be found in  \citet{FernandesSilva2020}.
\medskip

\begin{table}[t] 
\centering \small
\caption{Constraint combinations of the six test cases TC0--TC5.} 
\label{tab:test-cases}
\renewcommand{\arraystretch}{1.1}
\begin{tabular}{lcccccc} 
\hline Constraint & TC0 & TC1 & TC2 & TC3 & TC4 & TC5 \\
\hline 
Orientation & O & O & O & O & O & O \\ 
Full support & & FS & FS & FS & FS & FS \\ 
Weight limit & & & WL & WL & WL & WL \\ 
Load balancing & & & LB & LB & LB & LB \\ 
Priority & & & & P & P & P \\ 
Stacking & & & & & & ST \\ 
Positioning & & & & & & PO \\ 
\hline 
\end{tabular} 
\end{table}

\noindent
The ALNS algorithm was implemented in Rust 1.95.0 and compiled with optimization level 3. A first version of the ALNS algorithm was designed by the authors and first implemented as a Python prototype. Claude Opus~4.8 (Anthropic) was used to translate this prototype
into Rust and to improve its runtime. Claude Opus~5 and Claude Opus~5.5 (Anthropic)
assisted with the implementation and optimization of selected software features.
All AI-assisted code was reviewed and tested by the authors. The feasibility of
all reported solutions was verified by an independent checker.
\medskip

\noindent
Experiments were conducted on a Hetzner Cloud virtual machine (KVM) running AlmaLinux 9.8 (Linux kernel 5.14), equipped with 8 vCPUs on an AMD EPYC 7003 series (``Milan'') processor and 32 GB of RAM. For each benchmark instance, a runtime limit of 90 s was imposed, unless stated otherwise. Eight independent runs were executed concurrently, each using a single CPU core, and the best volume utilization obtained across all runs was reported. The available system memory was sufficient to accommodate all concurrent runs, and experiments were not limited by RAM capacity.

\subsection{Parameter Calibration} 
The ALNS configuration space consists of binary, categorical, integer, continuous, and structured parameters, including variable-size pools of parameterized destroy and repair operators. We calibrated these parameters using a custom procedure inspired by  Sequential Model-based Algorithm Configuration (SMAC) \citep{Hutter2011}. The procedure combines random exploration with a random-forest-based Bayesian optimization approach, in which a surrogate model is iteratively learned from previous configuration evaluations and used to guide the search toward promising regions of the configuration space. The procedure is summarized in Algorithm~\ref{alg:alns-tuning}.
The surrogate model was trained on evaluations obtained from an independent set of instances generated using the same procedure as the BR benchmark instances, but with different random seeds, thereby ensuring that the training instances have comparable characteristics while remaining distinct from the benchmark set.
\medskip

\noindent
The tuning procedure used a multi-fidelity evaluation scheme. An initial set of randomly sampled configurations was evaluated at low fidelity, i.e., a reduced time budget per run. The most promising configurations were subsequently re-evaluated at higher fidelity, i.e., a larger time budget, and used to initialize the model-based search. For each model-based iteration, all observations obtained at the current fidelity were used to fit a random-forest surrogate model.
\medskip

\noindent
The most promising configurations according to the above procedure were evaluated on an independent validation set. Specifically, configurations were ranked by predictive mean, and a diverse subset was formed by iteratively selecting the highest-ranked configuration that differed sufficiently from all previously selected configurations. The final configuration was selected exclusively from these  validation results. All configurations evaluated at the same fidelity were evaluated on identical instances and with identical random seeds, enabling paired comparisons.
More details on this procedure can be found in Appendix~\ref{s:param-calib-app}.
\medskip

\noindent
Finally, the operators included in this configuration were evaluated in an ablation study, and operators that did not contribute positively to volume utilization  were removed from the final configuration. 

\begin{algorithm}[t]
\caption{Multi-fidelity random-forest-based parameter calibration procedure}
\label{alg:alns-tuning}
\hspace*{\algorithmicindent} \textbf{Input:} \parbox[t]{0.85\linewidth}{Configuration space $\Theta$; fidelities $F_1$ and $F_2$; training instance set $\mathcal{I}_{\mathrm{train}}$; validation instance set $\mathcal{I}_{\mathrm{val}}$; number of random configurations $N_{\mathrm{rand}}$; Bayesian optimization iteration budget $N_{\mathrm{BO}}$; promotion count $N_{\mathrm{prom}}$}\\
 \hspace*{\algorithmicindent} \textbf{Output:} ALNS configuration $\boldsymbol{\theta}^{*}$
 \hrule
\begin{algorithmic}[1] 
 \State $\mathcal{D}_1 \gets \emptyset$ 
\For{$k = 1,\ldots,N_{\mathrm{rand}}$} \Comment{Initial random exploration} 
\State Sample a configuration $\boldsymbol{\theta}_k \sim \Theta$ 
\State $\mathbf{x}_k \gets \Call{Encode}{\boldsymbol{\theta}_k}$ 
\State $\mathrm y_k \gets \Call{Evaluate}{\boldsymbol{\theta}_k, \mathcal{I}_{\mathrm{train}}, F_1}$
\State $\mathcal{D}_1 \gets \mathcal{D}_1 \cup \{(\mathbf{x}_k, \mathrm y_k, \boldsymbol{\theta}_k)\}$ 
\EndFor 
\State Select the $N_{\mathrm{prom}}$ best configurations from $\mathcal{D}_1$
\State $\mathcal{D}_2 \gets \emptyset$
\State Re-evaluate the promoted configurations at fidelity $F_2$ 
\State Store the resulting observations in $\mathcal{D}_2$ 
\State $\mathrm y^{\mathrm{best}} \gets \max\{\mathrm y \mid (\mathbf{x},\mathrm y,\boldsymbol{\theta}) \in \mathcal{D}_2\}$
\For{$k = 1,\ldots,N_{\mathrm{BO}}$} \Comment{Random-forest-based Bayesian optimization} 
\State Fit a surrogate model of 40 randomized regression trees to $\mathcal{D}_2$ 
\State $\Theta_{\mathrm{cand}} \gets \Call{GenerateCandidates}{\mathcal{D}_2,\Theta}$  \Comment{Random samples, mutations, and crossovers} 
\ForAll{$\boldsymbol{\theta} \in \Theta_{\mathrm{cand}}$} 
\State $\mathbf{x} \gets \Call{Encode}{\boldsymbol{\theta}}$ 
\State $\widehat{\mu}(\boldsymbol{\theta}) \gets$ mean prediction across the trees 
\State $\widehat{\sigma}(\boldsymbol{\theta}) \gets$ sample standard deviation across the tree predictions 
\State $\operatorname{EI}(\boldsymbol{\theta}) \gets \Call{ExpectedImprovement}{\widehat{\mu}(\boldsymbol{\theta}), \widehat{\sigma}(\boldsymbol{\theta}), \mathrm y^{\mathrm{best}}}$
\EndFor
\State Select an unseen candidate $\boldsymbol{\theta}_k$ with a strong bias toward the candidates having the largest $\operatorname{EI}(\boldsymbol{\theta})$ 
\State $\mathrm y_k \gets \Call{Evaluate}{\boldsymbol{\theta}_k, \mathcal{I}_{\mathrm{train}},F_2}$ 
\State $\mathcal{D}_2 \gets \mathcal{D}_2 \cup \{(\Call{Encode}{\boldsymbol{\theta}_k}, \mathrm y_k,\boldsymbol{\theta}_k)\}$ 
\State $\mathrm y^{\mathrm{best}} \gets \max\{\mathrm y^{\mathrm{best}},\mathrm y_k\}$
\EndFor 
\State Select a set $\Theta_{\mathrm{prom}}$ of promising configurations from $\mathcal{D}_2$ \Comment{Independent validation} 
\ForAll{$\boldsymbol{\theta} \in \Theta_{\mathrm{prom}}$} 
\State $\mathrm y_{\mathrm{val}}(\boldsymbol{\theta}) \gets \Call{Evaluate}{\boldsymbol{\theta}, \mathcal{I}_{\mathrm{val}},F_{2}}$ \EndFor 
\State $\boldsymbol{\theta}^{*} \gets \arg\max_{\boldsymbol{\theta}\in\Theta_{\mathrm{prom}}} \mathrm y_{\mathrm{val}}(\boldsymbol{\theta})$ 
\State \Return $\boldsymbol{\theta}^{*}$ 
\end{algorithmic}
\end{algorithm}

\subsection{Ablation Study} 
\label{ss:sensitivity-analysis}
The importance of block building, simulated annealing, rotation operators, swap operators, mirror operators, adaptive operator weights, infeasibility and individual types of destroy and repair operators was evaluated by an ablation study. To test the absence of block building, the repair operators packed boxes instead of blocks. Simulated annealing was replaced with hill-climbing, and the adaptive operator weights were replaced by constant weights. The remaining components were evaluated by removing the respective operator type or mechanism from the algorithm and comparing the resulting performance with that of the full algorithm. See Table~\ref{tab:search_components} and Table~\ref{tab:destroy_repair} for the results on Test Case~1 and Tables~\ref{tab:search_components_t3} and \ref{tab:destroy_repair_t3} for the results of Test Case~3.
\medskip

\noindent
It can be observed that individual types of destroy and repair operators only have a minor impact on the overall performance, except for the VCS repair operators, whereas block building is a crucial part of the algorithm and allowing infeasible solutions in Test Case~3 is critical for achieving high-volume solutions. The adaptive weights of the operators contribute 0.38 percentage points of average volume utilization in Test Case~3. For Test Case~1, rotation operators, the box-count-based destroy operator, and the greedy repair operators following a  best-volume-fit with shorter leftover axis split and a best-long-side-fit with minimum area split had a slightly negative or neutral impact on the performance of the algorithm and were thus removed from the final configuration. For Test Case~3, rotation operators, swap operators, mirror operators, the destroy operators based on depth, stacking, and box count, and the repair operator using a greedy best-long-side-fit with longer axis split strategy were removed from the configuration. The destroy operator based on stacking was added again for Test Case~5, as it contributes positively there. Table~\ref{tab:ablation-improvements} presents a comparison of the performance of the configurations before and after the modifications motivated by the ablation study.

Further details on the final configurations can be found in Appendix~\ref{s:config-app}. 

\begin{table}[t] 
\centering \scriptsize 
\caption{Impact of acceptance criterion and search components in Test Case~1 with one 30-second run per instance.}
\renewcommand{\tabcolsep}{1mm} 
\begin{tabular}{lcccccc}
\hline
Class & baseline & \makecell{packing \\ individual boxes} & \makecell{no simulated \\ annealing} & \makecell{no rotation \\ operators} & \makecell{no swap \\ operators} & \makecell{constant \\ operator weights} \\
\hline
BR1 & 93.18 & 89.01 & 92.08 & 93.26 & 93.15 & 93.25 \\
BR2 & 93.64 & 89.85 & 92.66 & 93.70 & 93.66 & 93.74 \\
BR3 & 94.04 & 90.59 & 92.42 & 94.01 & 93.98 & 94.06 \\
BR4 & 93.86 & 90.73 & 92.35 & 93.90 & 93.88 & 93.81 \\
BR5 & 93.69 & 90.78 & 92.19 & 93.92 & 93.76 & 93.83 \\
BR6 & 93.60 & 90.85 & 91.74 & 93.66 & 93.44 & 93.47 \\
BR7 & 93.03 & 90.76 & 90.69 & 93.02 & 92.92 & 92.97 \\
BR8 & 92.12 & 90.52 & 89.78 & 92.33 & 92.10 & 92.03 \\
BR9 & 91.35 & 89.93 & 88.90 & 91.51 & 91.53 & 91.20 \\
BR10 & 90.75 & 89.51 & 88.10 & 91.00 & 90.63 & 90.42 \\
\hline
BR1--BR10 & 92.93 & 90.25 & 91.09 & 93.03 & 92.90 & 92.88 \\
$\Delta$ & & -2.68 & -1.84 & +0.10 & -0.03 & -0.05 \\
\hline
\end{tabular}
\label{tab:search_components} 
\end{table}

\begin{table}[t] 
\centering \scriptsize
\caption{Impact of destroy and repair operators in Test Case~1 with one 30-second run per instance.} 
\renewcommand{\tabcolsep}{1.5mm}
\begin{tabular}{lcccccccc} 
\hline Class & baseline & \makecell{no destroy \\ operator \\ based on \\ box counts} & \makecell{no destroy \\ operator \\ based on \\ low volume \\ utilization} & \makecell{no repair \\ operator \\ based on \\ best-short- \\ side-fit \\ with \\ longer \\ axis split } & \makecell{no repair \\ operator \\ based on \\ best-short- \\ side-fit \\ with \\ minimum \\ area split} & \makecell{no repair \\ operator \\ based on \\ best-volume-fit \\ with \\ shorter leftover \\ axis split } & \makecell{no repair \\ operator \\ based on \\ best-long-\\ side-fit \\ with \\ minimum \\ area split} & \makecell{no repair \\ operator \\ based on \\ VCS} \\
\hline
BR1 & 93.18 & 92.91 & 93.12 & 93.13 & 93.09 & 93.20 & 93.15 & 92.70 \\ 
BR2 & 93.64 & 93.66 & 93.55 & 93.64 & 93.52 & 93.57 & 93.58 & 92.98 \\
BR3 & 94.04 & 94.03 & 93.82 & 93.95 & 94.00 & 94.02 & 94.03 & 93.34 \\
BR4 & 93.86 & 93.87 & 93.78 & 93.89 & 93.84 & 93.85 & 93.83 & 93.03 \\
BR5 & 93.69 & 93.89 & 93.76 & 93.59 & 93.57 & 93.71 & 93.74 & 93.11 \\
BR6 & 93.60 & 93.61 & 93.50 & 93.45 & 93.56 & 93.69 & 93.61 & 92.79 \\
BR7 & 93.03 & 92.98 & 92.85 & 92.95 & 92.91 & 93.01 & 92.85 & 92.21 \\ 
BR8 & 92.12 & 92.23 & 92.00 & 92.09 & 91.96 & 92.26 & 92.19 & 91.39 \\
BR9 & 91.35 & 91.42 & 91.42 & 91.50 & 91.45 & 91.46 & 91.53 & 90.70 \\
BR10 & 90.75 & 90.81 & 90.66 & 90.79 & 90.72 & 90.63 & 90.95 & 90.08 \\
\hline 
BR1--BR10 & 92.93 & 92.94 & 92.85 & 92.90 & 92.86 & 92.94 & 92.95 & 92.23 \\
$\Delta$ & & +0.01 & -0.08 & -0.03 & -0.07 & +0.01 & +0.02 & -0.70 \\
\hline 
\end{tabular}
\label{tab:destroy_repair} 
\end{table}

\begin{table}[t] 
\centering \scriptsize 
\caption{Impact of acceptance criterion and search components in Test Case~3 with one 30-second run per instance.}
\renewcommand{\tabcolsep}{1mm} 
\begin{tabular}{lcccccccc}
\hline
Class & baseline & \makecell{packing individual \\ boxes} & \makecell{no simulated \\ annealing} & \makecell{no rotation \\ operators} & \makecell{no swap \\ operators} & \makecell{no mirror \\ operators} & \makecell{constant \\ operator weights} & \makecell{ no intermediate \\ infeasibility} \\
\hline
BR1 & 89.91 & 86.68 & 88.81 & 89.89 & 89.98 & 89.96 & 89.90 & 89.02 \\
BR2 & 90.74 & 87.76 & 89.65 & 90.72 & 90.70 & 90.79 & 90.67 & 89.13 \\
BR3 & 91.72 & 89.34 & 90.36 & 91.88 & 91.79 & 91.90 & 91.48 & 89.33 \\
BR4 & 91.97 & 89.38 & 90.37 & 91.91 & 92.05 & 92.10 & 91.77 & 88.95 \\
BR5 & 92.20 & 89.70 & 90.21 & 92.23 & 92.13 & 92.36 & 91.82 & 88.49 \\
BR6 & 91.73 & 89.49 & 90.12 & 91.82 & 91.87 & 91.96 & 91.55 & 87.66 \\
BR7 & 91.65 & 89.41 & 89.62 & 91.64 & 91.75 & 91.65 & 91.03 & 86.74 \\
BR8 & 90.68 & 88.83 & 88.32 & 90.87 & 90.71 & 90.70 & 90.03 & 84.31 \\
BR9 & 89.47 & 88.10 & 87.04 & 89.70 & 89.79 & 90.03 & 88.73 & 81.92 \\
BR10 & 88.33 & 86.87 & 85.99 & 88.53 & 88.69 & 88.87 & 87.58 & 79.21 \\
\hline
BR1--BR10 & 90.84 & 88.56 & 89.05 & 90.92 & 90.95 & 91.03 & 90.46 & 86.48 \\
$\Delta$ & & -2.28 & -1.79 & +0.08 & +0.11 & +0.19 & -0.38 & -4.36 \\
\hline
\end{tabular}
\label{tab:search_components_t3} 
\end{table}

\begin{table}[t]
\centering \scriptsize 
\caption{Impact of destroy and repair operators in Test Case~3 with one 30-second run per instance.} 
\renewcommand{\tabcolsep}{1mm}
\begin{tabular}{lcccccccc} 
\hline 
Class & baseline & \makecell{no destroy \\ operator \\ based on \\ depth} & \makecell{no destroy \\ operator \\ based on \\ stacking} & \makecell{no destroy \\ operator \\ based on \\ box counts} & \makecell{no repair \\ operator \\ based on \\ best-short-side-fit \\ with \\ minimum area split} & \makecell{no repair \\ operator \\ based on \\ best-long-side-fit \\ with \\ longer axis split} & \makecell{no repair \\ operator \\ based on \\ best-volume-fit \\ with \\ shorter axis split} & \makecell{no repair \\ operator  \\ based on \\ VCS} \\ 
\hline
BR1 & 89.91 & 89.78 & 89.92 & 89.92 & 89.82 & 89.74 & 89.75 & 89.45 \\
BR2 & 90.74 & 90.52 & 90.76 & 90.67 & 90.63 & 90.69 & 90.54 & 90.31 \\
BR3 & 91.72 & 91.72 & 91.80 & 91.69 & 91.70 & 91.75 & 91.58 & 91.29 \\
BR4 & 91.97 & 91.97 & 91.97 & 91.86 & 91.89 & 91.95 & 91.89 & 91.42 \\
BR5 & 92.20 & 92.15 & 92.15 & 92.35 & 92.15 & 92.26 & 91.89 & 91.54 \\
BR6 & 91.73 & 91.87 & 91.86 & 92.04 & 91.80 & 92.02 & 91.78 & 91.21 \\
BR7 & 91.65 & 91.60 & 91.64 & 91.86 & 91.53 & 91.63 & 91.41 & 90.89 \\
BR8 & 90.68 & 90.72 & 90.81 & 91.05 & 90.73 & 90.72 & 90.49 & 89.90 \\ 
BR9 & 89.47 & 89.65 & 89.61 & 90.17 & 89.32 & 89.64 & 89.53 & 88.84 \\ 
BR10 & 88.33 & 88.49 & 88.75 & 88.93 & 87.83 & 88.61 & 88.21 & 87.77 \\
\hline
BR1--BR10 & 90.84 & 90.85 & 90.93 & 91.05 & 90.74 & 90.90 & 90.71 & 90.26 \\ 
$\Delta$ &  & +0.01 & +0.09 & +0.21 & -0.10 & +0.06 & -0.13 & -0.58 \\
\hline 
\end{tabular}
\label{tab:destroy_repair_t3} 
\end{table}

\begin{table}[t]
\centering \small
\caption{Average volume utilization (\%) obtained by ALNS before and after ablation improvements for Test Case~0.}
\begin{tabular}{lcc}
\hline
Class & \makecell{ALNS \\ before ablation \\ improvements }& ALNS \\
\hline 
BR1 & 94.31 & \textbf{94.33} \\ 
BR2 & \textbf{94.99} & 94.95 \\
BR3 & 95.47 & \textbf{95.50} \\
BR4 & 95.41 & \textbf{95.45} \\
BR5 & 95.39 & \textbf{95.40} \\ 
BR6 & 95.29 & \textbf{95.40} \\
BR7 & 94.95 & \textbf{95.15} \\ 
BR8 & 94.65 & \textbf{94.78} \\
BR9 & 94.22 & \textbf{94.49} \\ 
BR10 & 93.92 & \textbf{94.24} \\
\hline
BR1--BR10 & 94.86 & \textbf{94.97} \\ 
Runtime &  8 runs of 90 s &  8 runs of 90 s \\ 
\hline 
\end{tabular}
\label{tab:ablation-improvements} 
\end{table}

\subsection{Results on Benchmark Instances}
The obtained results are benchmarked against the tree-search method CLTRS (Container Loading by Tree Search) of \citet{Fanslau2010}, the current state-of-the-art approach for guillotine single container loading on weakly and medium heterogeneous instances. For heterogeneous instances, comparisons are performed with the guillotine tree-search algorithms of \citet{Liu2014} and \citet{Liu2017}, which represent the state of the art for these instances. 
Moreover, for instances with axle-load constraints, we include a comparison with the genetic approach proposed by \citet{Ramos2018}. For variants incorporating practical loading constraints, we compare ALNS with the wall-building method of \citet{FernandesSilva2020}, which provides a benchmark for instances with many practical constraints. Unlike the previously mentioned methods, the latter two approaches do not enforce guillotine constraints and are included as additional benchmarks due to the lack of suitable guillotine-constrained algorithms for these practical variants.
\medskip

\noindent
The following results are reported as averages over the 100 instances per BR class. Because the studies differ in hardware, implementation language, parallelization, and reporting protocol, their runtimes are not directly comparable. In particular, our primary results report the best solution from eight independent 90-second runs, corresponding to 90 seconds of wall-clock time when executed in parallel and 720 CPU-seconds in total.

\subsubsection{Results on BR Instances}
Table~\ref{tab:runtime_comparison} examines the effects of runtime and multi-start aggregation for Test Case~0. Increasing the runtime from 30 to 90 seconds improves the mean single-run utilization from 94.09\% to 94.38\%. Over the same interval, the best-of-eight result rises from 94.78\% to 94.97\%. At 90 seconds, selecting the best of eight runs yields a further gain of 0.59 percentage points over the mean run. Both additional search time and independent restarts therefore contribute to the final performance, although the benefit of the multi-start protocol is larger. In the following, only the best out of eight runs is reported.
\medskip

\noindent
Table~\ref{tab:support_gap_comparison} evaluates the effect of the support parameters. Requiring full support reduces the average utilization from 94.97\% without support constraints to 94.17\%, a loss of 0.80 percentage points. Relaxing the required support fraction to 90\% recovers 0.48 percentage points, while further relaxation to 80\% and 70\% only provides another 0.07 and 0.09 percentage points, respectively. Thus, most of the benefit is obtained by allowing a small amount of overhang. Relaxing the threshold below 90\% yields only marginal additional improvements. The influence of the support gap is comparatively small. With full support, increasing the permitted support gap from 0 to 3 raises the average utilization from 94.17\% to 94.26\%.
\medskip

\noindent
Tables~\ref{tab:comparison_nosupp} and \ref{tab:comparison_support} compare ALNS with the reference methods. Our ALNS reaches on average 94.97\% volume utilization for the BR instances without support constraints and 94.17\% for the full-support variant. This is only a difference of 0.80 percentage points, which is a smaller drop than the difference of 1.12 percentage points by \citeauthor{Fanslau2010}, indicating that the proposed ALNS handles full-support requirements effectively.
\medskip

\noindent
For Test Case~0, ALNS outperforms the CLTRS algorithm of \citeauthor{Fanslau2010} on instance classes BR3--BR10, corresponding to instances with at least eight distinct box types. As shown in Table~\ref{tab:runtime_comparison}, even the 30-second best-of-eight variant is competitive with the approach by \citeauthor{Fanslau2010}. For the full-support variant, ALNS achieves the best results among all compared methods on BR3--BR10 and additionally outperforms the approaches of \citet{Liu2017} and \citeauthor{FernandesSilva2020} across all instance classes.

\begin{table}[t]
\centering \small
\caption{Average volume utilization (\%) obtained by ALNS without support constraints under different runtime limits and aggregation methods.} 
\begin{tabular}{lcccc} 
\hline 
Class & Mean & Best & Mean & Best \\ 
Runtime & 8 runs of 30 s &  8 runs of 30 s & 8 runs of 90 s & 8 runs of 90 s \\ 
\hline BR1 & 93.60 & 94.13 & 93.87 & 94.33 \\ 
BR2 & 94.26 & 94.78 & 94.51 & 94.95 \\ 
BR3 & 94.72 & 95.37 & 94.98 & 95.50 \\
BR4 & 94.62 & 95.32 & 94.90 & 95.45 \\
BR5 & 94.62 & 95.29 & 94.84 & 95.40 \\
BR6 & 94.54 & 95.22 & 94.80 & 95.40 \\ 
BR7 & 94.17 & 94.91 & 94.46 & 95.15 \\
BR8 & 93.79 & 94.53 & 94.12 & 94.78 \\
BR9 & 93.46 & 94.25 & 93.77 & 94.49 \\
BR10 & 93.16 & 93.97 & 93.51 & 94.24 \\
\hline 
BR1--BR10 & 94.09 & 94.78 & 94.38 & 94.97 \\
\hline 
\end{tabular} 
\label{tab:runtime_comparison}
\end{table}

\begin{table}[htbp] 
\centering \small 
\caption{Average volume utilization (\%) obtained by ALNS under different support requirements.} 
\renewcommand{\tabcolsep}{1.4mm} 
\begin{tabular}{lccccc} 
\hline 
Class & \makecell{100\% support\\ support gap 0} & \makecell{90\% support\\ support gap 0} & \makecell{80\% support\\ support gap 0} & \makecell{70\% support\\ support gap 0} & \makecell{100\% support\\ support gap 3} \\ 
\hline
BR1 & 93.85 & 94.07 & 94.21 & 94.14 & 93.87 \\
BR2 & 94.39 & 94.69 & 94.74 & 94.76 & 94.44 \\
BR3 & 95.00 & 95.32 & 95.38 & 95.37 & 95.04 \\ 
BR4 & 94.86 & 95.14 & 95.24 & 95.27 & 94.86 \\
BR5 & 94.82 & 95.16 & 95.18 & 95.23 & 94.83 \\
BR6 & 94.78 & 95.18 & 95.23 & 95.24 & 94.81 \\
BR7 & 94.37 & 94.91 & 94.90 & 94.97 & 94.40 \\
BR8 & 93.73 & 94.41 & 94.46 & 94.49 & 93.86 \\ 
BR9 & 93.20 & 94.00 & 94.09 & 94.13 & 93.41 \\
BR10 & 92.72 & 93.62 & 93.76 & 93.81 & 93.03 \\ 
\hline 
BR1--BR10 & 94.17 & 94.65 & 94.72 & 94.74 & 94.26 \\ 
Runtime & 8 runs of 90 s & 8 runs of 90 s & 8 runs of 90 s & 8 runs of 90 s & 8 runs of 90 s \\
\hline 
\end{tabular} 
\label{tab:support_gap_comparison} 
\end{table}

\begin{table}[t] 
\centering \small
\caption{Average volume utilization (\%) for Test Case~0: orientation constraints.}
\begin{tabular}{lcc} 
\hline
Class & \citet{Fanslau2010} & ALNS \\ 
\hline
BR1 & \textbf{95.05} & 94.33 \\
BR2 & \textbf{95.43} & 94.95 \\ 
BR3 & 95.47 & \textbf{95.50} \\
BR4 & 95.18 & \textbf{95.45} \\ 
BR5 & 95.00 & \textbf{95.40} \\
BR6 & 94.79 & \textbf{95.40} \\ 
BR7 & 94.24 & \textbf{95.15} \\ 
BR8 & 93.70 & \textbf{94.78} \\
BR9 & 93.44 & \textbf{94.49} \\
BR10 & 93.09 & \textbf{94.24} \\
\hline
BR1--BR10 & 94.54 & \textbf{94.97} \\ 
Runtime & 240 s & 8 runs of 90 s\\
\hline 
\end{tabular} 
\label{tab:comparison_nosupp} 
\end{table}

\begin{table}[htbp] 
\centering \small
\caption{Average volume utilization (\%) for Test Case~1: orientation and full-support constraints.}
\renewcommand{\tabcolsep}{1.4mm}
\begin{tabular}{lcccccc}
\hline
Class & \makecell{\citeauthor{Fanslau2010}\\ (\citeyear{Fanslau2010})} & \makecell{\citeauthor{Ramos2018}\\ (\citeyear{Ramos2018})} & \makecell{\citeauthor{Liu2014}\\ (\citeyear{Liu2014})} & \makecell{\citeauthor{Liu2017}\\ (\citeyear{Liu2017})} & \makecell{\citeauthor{FernandesSilva2020}\\ (\citeyear{FernandesSilva2020})} & ALNS \\ 
\hline
BR1 & \textbf{94.51} & 93.86 & 90.57 & 90.62 & 92.64 & 93.85 \\
BR2 & \textbf{94.73} & 94.55 & 91.46 & 91.51 & 92.88 & 94.39 \\ 
BR3 & 94.74 & 94.75 & 92.39 & 92.43 & 93.05 & \textbf{95.00} \\ 
BR4 & 94.41 & 94.63 & 92.33 & 92.35 & 92.54 & \textbf{94.86} \\
BR5 & 94.13 & 94.38 & 92.42 & 92.45 & 92.13 & \textbf{94.82} \\ 
BR6 & 93.85 & 94.24 & 92.35 & 92.37 & 91.85 & \textbf{94.78} \\ 
BR7 & 93.20 & 93.82 & 92.11 & 92.13 & 90.89 & \textbf{94.37} \\
BR8 & 92.26 & 93.16 & 91.93 & 91.95 & --- & \textbf{93.73} \\
BR9 & 91.48 & 92.62 & 91.61 & 91.64 & --- & \textbf{93.20} \\ 
BR10 & 90.86 & 92.09 & 91.39 & 91.42 & --- & \textbf{92.72} \\
\hline 
BR1--BR7 & 94.22 & 94.32 & 91.95 & 91.98 & 92.28 & \textbf{94.58} \\ 
BR1--BR10 & 93.42 & 93.81 & 91.86 & 91.89 & --- & \textbf{94.17} \\ 
Mean Runtime & 240 s & 48.4 s & 95.7 s & 162.5 s & 900 s & 8 runs of 90 s \\
\hline 
\end{tabular}  
\label{tab:comparison_support} 
\end{table}

\subsubsection{Results on Extended BR Instances} 
Tables~\ref{tab:comparison_load-balance}, \ref{tab:comparison_prios1}, \ref{tab:comparison_prios2}, and \ref{tab:comparison_stacking} report the results for Test Cases~2--5, respectively. Test Case~2 considers full support, weight constraints, and load-balancing constraints, Test Cases~3 and 4 additionally include priority constraints with two different priority settings, and Test Case~5 further incorporates positioning and stacking constraints.
\medskip

\noindent
For the proposed ALNS, the largest decrease in average volume utilization occurs between Test Cases~1 and 2, where axle-load and weight constraints are introduced, and between Test Cases~4 and 5, where positioning and stacking constraints are added. In contrast, the smallest change is observed between Test Cases~3 and 4, which differ only in the assigned box priorities. The average volume utilization decreases by merely 0.01 percentage points, compared to a reduction of 0.28 percentage points for the method of \citeauthor{FernandesSilva2020} between the same test cases.
\medskip

\noindent
For Test Case~2 with  full support, weight constraints, and load-balancing constraints, ALNS outperforms the method by \citeauthor{FernandesSilva2020} on all instance classes and the method of \citet{Ramos2018} on instance classes BR3--BR10. For Test Cases~3 and 4, which additionally consider priorities, ALNS achieves better results than the approach by \citet{FernandesSilva2020}. For Test Case~5, it is better than \citeauthor{FernandesSilva2020} for BR3--BR7 if the non-strict stacking variant of fragile boxes is considered and for BR4--BR7 under the strict stacking variant.
\medskip

\noindent
A small number of instances are provably infeasible: one instance in each of Test Cases~3 and 5 and nine instances in Test Case~4 (see Appendix~\ref{ssec:infeasible_t3+t4+t5}). Additionally, the ALNS implementation does not obtain a feasible solution for four instances in Test Case~4 and three instances in Test Case~5. 
Since each test case comprises 1,000 instances, the number of unresolved instances remains small. Instances for which no feasible solution was found are excluded from the reported average volume utilization.

\begin{table}[tbhp] 
\centering \small
\caption{Average volume utilization (\%) for Test Case~2: orientation, full support, weight-limit, and load-balancing constraints.} 
\begin{tabular}{lccc}
\hline
Class & \citet{FernandesSilva2020} & \citet{Ramos2018} & ALNS \\
\hline 
BR1 & 90.08 & \textbf{91.31} & 91.10 \\
BR2 & 90.83 & \textbf{92.40} & 92.13 \\
BR3 & 91.85 & 93.32 & \textbf{93.38} \\
BR4 & 91.56 & 93.58 & \textbf{93.62} \\ 
BR5 & 91.33 & 93.60 & \textbf{93.92} \\
BR6 & 90.67 & 93.48 & \textbf{93.67} \\ 
BR7 & 89.64 & 93.35 & \textbf{93.58} \\
BR8 & --- & 92.92 & \textbf{93.10} \\
BR9 & --- & 92.45 & \textbf{92.61} \\
BR10 & --- & 92.01 & \textbf{92.02} \\ 
\hline
BR1--BR7 & 90.85 & 93.01 & \textbf{93.06} \\ 
BR1--BR10 & --- & 92.84 & \textbf{92.91} \\
Mean Runtime & 900 s & 65 s & 8 runs of 90 s \\ 
\hline
\end{tabular} 
\label{tab:comparison_load-balance} 
\end{table}

\begin{table}[tbhp]
\centering \small
\caption{Average volume utilization (\%) for Test Case~3: orientation, full support, weight-limit, load-balancing, and priority constraints.}
\begin{tabular}{lcc}
\hline
Class & \citet{FernandesSilva2020} & ALNS \\
\hline BR1 & 89.48 & \textbf{90.50} \\ 
BR2 & 89.90 & \textbf{91.51} \\
BR3 & 90.52 & \textbf{92.81} \\
BR4 & 90.88 & \textbf{93.15} \\ 
BR5 & 90.79 & \textbf{93.43} \\
BR6 & 89.68 & \textbf{93.37} \\
BR7 & 86.91 & \textbf{93.32} \\ 
BR8 & --- & \textbf{92.85} \\
BR9 & --- & \textbf{92.32} \\ 
BR10 & --- & \textbf{91.71} \\ 
\hline 
BR1--BR7 & 89.74 & \textbf{92.58} \\ 
BR1--BR10 & --- & \textbf{92.50} \\ 
Runtime & 900 s & 8 runs of 90 s \\ \hline
\end{tabular}
\label{tab:comparison_prios1}
\end{table}

\begin{table}[t]
\centering \small
\caption{Average volume utilization (\%) for Test Case~4: orientation, full support, weight-limit, load-balancing, and priority constraints under the second priority assignment. Note that ALNS found no feasible solution for some of the instances from BR1 and BR2 and these instances were not included in the averaged numbers. Some of these instances can be proven to be infeasible (see Appendix~\ref{ssec:infeasible_t3+t4+t5}).} \label{tab:comparison_prios2}
\begin{tabular}{lcc} 
\hline
Class & \citet{FernandesSilva2020} & ALNS\\ 
\hline
BR1 & 89.17 & \textbf{90.57} \\
BR2 & 89.19 & \textbf{91.45} \\ 
BR3 & 90.75 & \textbf{92.86} \\ 
BR4 & 90.43 & \textbf{93.23} \\ 
BR5 & 90.30 & \textbf{93.38} \\
BR6 & 89.99 & \textbf{93.25} \\
BR7 & 86.42 & \textbf{93.22} \\
BR8 & --- & \textbf{92.91} \\ 
BR9 & --- & \textbf{92.38} \\ 
BR10 & --- & \textbf{91.68} \\
\hline
BR1--BR7 & 89.46 & \textbf{92.57} \\
BR1--BR10 & --- & \textbf{92.49} \\ 
Runtime & 900 s & 8 runs of 90 s \\ 
\hline
\end{tabular} 
\end{table}

\begin{table}[t] 
\centering \small 
\caption{Average volume utilization (\%) for Test Case~5: orientation, full support, weight-limit, load-balancing, priority, positioning, and stacking constraints. *This value is not possible with strict stacking (see Appendix~\ref{ssec:upper_t5}).} 
\begin{tabular}{lccc}
\hline
Class & \citet{FernandesSilva2020} & ALNS & \makecell{ALNS \\ strict stacking} \\
\hline 
BR1 & 89.24* & 86.53 & 76.30 \\
BR2 & 89.44 & 89.07 & 85.15 \\
BR3 & 90.71 & 90.84 & 89.53 \\
BR4 & 90.44 & 91.74 & 90.46 \\
BR5 & 90.22 & 92.35 & 91.41 \\ 
BR6 & 88.03 & 92.52 & 91.97 \\ 
BR7 & 86.67 & 92.52 & 92.26 \\
BR8 & --- & 92.11 & 92.02 \\
BR9 & --- & 91.63 & 91.54 \\ 
BR10 & --- & 90.89 & 90.85 \\ 
\hline BR1--BR7 & 89.25 & 90.80 & 88.15 \\ 
BR1--BR10 & --- & 91.02 & 89.15 \\ 
Runtime & 900 s &8 runs of 90 s & 8 runs of 90 s \\ 
\hline
\end{tabular} 
\label{tab:comparison_stacking} 
\end{table}

\section{Conclusion}\label{ss:conclusion}
In this paper, we addressed the Single Container Loading Problem with practical loading constraints, including support, orientation, priority, positioning, stacking, weight-limit, and load-balancing requirements. We proposed a block-based Adaptive Large Neighborhood Search framework that operates on a guillotine-tree representation of the packing. The guillotine tree provides a hierarchical decomposition of the container into subregions induced by the cutting pattern, enabling efficient region selection and the design of effective neighborhood operators. Combined with the acceptance of intermediate infeasible solutions and a penalty mechanism that progressively increases the cost of constraint violations as the search progresses, this yields strong overall performance.
\medskip

\noindent
Furthermore, we introduced a data-driven learning procedure that combines random exploration, multi-fidelity evaluations, and random-forest-based Bayesian optimization to configure a heterogeneous parameter space containing both numerical parameters and variable-size pools of parameterized neighborhood operators.
\medskip

\noindent
Computational experiments on benchmark instances show that the proposed approach consistently outperforms existing guillotine-based methods on medium- and high-heterogeneity instances and achieves new best-known results for instances incorporating practical loading constraints. 
\medskip

\noindent
The proposed ALNS algorithm introduces a novel large neighborhood search framework that combines flexible modifications of large portions of a solution with the preservation of well-packed substructures. To the best of our knowledge, this combination has not previously been explored in three-dimensional container loading algorithms, thereby opening up new avenues for research in the field.
\medskip

\noindent
Future work could investigate alternative block-generation procedures, combine the approach with a tree search for weakly heterogeneous instances, or extend the work to multi-container loading problems or other variants of three-dimensional packing problems.

\clearpage

\section*{Data Availability Statement}
The benchmark instances used in this study are publicly available
from \url{https://people.brunel.ac.uk/~mastjjb/jeb/orlib/thpackinfo.html}
and \url{https://doi.org/10.17632/vcp6btht2h.1} and were introduced
by \citet{Bischoff1995} and \citet{FernandesSilva2020}, respectively.
The BR8--BR10 instances extended with practical constraints for this
study, following the approach of \citet{FernandesSilva2020}, are
publicly available at \url{https://doi.org/10.3217/hz5wb-4fv03}.
The source code of the proposed algorithm cannot be shared because
it was developed as part of a project with an industrial partner
and is subject to a confidentiality agreement.
To support reproducibility, Section~\ref{ss:methodology} provides
a detailed description of the algorithm, including pseudocode and
parameter settings (Table~\ref{tab:selected-configurations}).

\section*{Acknowledgements}
This research was carried out within the FFG research project
FO999910233 ``Artificial Intelligence for Improved 
Container Loading Efficiency (AI4CL)'', which is managed by the 
Austrian Research Promotion Agency (FFG) and funded as part of 
the AI for Green 2023 call of the Republic of Austria.
AI4CL is a joint research project of the combinatorial optimization group at TU Graz and the company S2data GmbH. Parts of this research were conducted during Isabel Pretterhofer's research stay at the Technical University of Denmark with David Pisinger, supported by the Harald Kainz Mobility Programme of TU Graz. David Pisinger was funded by the ERC-ADG project 101093188 DECIDE.

\section*{Declaration of generative AI and AI-assisted technologies in the manuscript preparation process}
During the preparation of this work the authors used GPT-5.6 (OpenAI) and Claude Opus 5.5 (Anthropic) to enhance the clarity and readability of the manuscript. Claude Opus 5.5 was used to generate explanatory images and to identify potentially relevant publications and research directions to improve the completeness of the literature review. Claude Opus 4.8 was used for translating a prototype ALNS algorithm from Python to Rust and for runtime improvements. Claude Opus 5 and Claude Opus 5.5 were used to assist with the implementation and optimization of selected software features. GPT-5.6 was additionally used to support the derivation and validation of components of the Mixed Integer Nonlinear Program. After using these tools/services, the authors reviewed and edited the content as needed and take full responsibility for the content of the published article.

\clearpage

\bibliographystyle{cas-model2-names}

\bibliography{ALNS_paper}

\appendix
\counterwithin{equation}{section}

\section{Formal Definition of the SCLP with Practical Constraints}\label{ss:formal}
This section formally defines the SCLP with practical constraints and presents a mixed-integer nonlinear programming formulation in Section~\ref{MILP:ssec}.
The formulation includes all constraints described in Section~\ref{ss:problem_description}, except for guillotine separability, which is enforced separately by the solution representation.

\subsection{The Single Container Loading Problem} 
Recall the definitions and notation used in Section~\ref{ss:problem_description}. We assume that the dimensions \((l_b, w_b, h_b) \in \mathbb Z^3_{>0}\) of each box \(b \in B\) are integers. Furthermore, let \(v_b=l_bw_bh_b\) denote the volume of box \(b\). The binary variable \(u_b\) indicates whether box \(b\) is packed. Then the objective is to select and pack a subset of the available boxes into the container so as to maximize the total packed volume \( \sum_{b \in B} u_b v_b,  \) where each box must be placed orthogonally, that is, with its faces parallel to the container walls.  Constraints~\eqref{con:x-containment}--\eqref{con:z-containment} ensure that packed boxes lie entirely within the container, while unpacked boxes are fixed at the origin. 
\medskip

\noindent
Additionally, every two boxes \(b, c \in B \text{ with } b\neq c, u_b = 1, u_c = 1\) must not overlap. This means that there exists a dimension \(d \in \{x,y,z\}\) such that the intervals occupied by \(b\) and \(c\) along dimension \(d\) have disjoint interiors. 
To model this condition, the following relative position variables are introduced
\( \delta_{bc}^{d} \in \{0,1\}, \; \text{for } d \in \{x, y, z\}\) where \(\delta_{bc}^{x} = 1\) implies that  \(b\) is entirely in front of \(c\) with respect to the \(x\)-axis, i.e., \(x_b + \hat{x}_b \leq x_c\).  The meanings of \(\delta_{bc}^{y}\) and \(\delta_{bc}^{z}\) are defined  analogously for the \(y\)-axis  and \(z\)-axis, respectively.  Hence, \[ \delta_{bc}^{x} + \delta_{cb}^{x} + \delta_{bc}^{y} + \delta_{cb}^{y} + \delta_{bc}^{z} + \delta_{cb}^{z} \geq u_b + u_c - 1 \] ensures that the boxes are separated in at least one dimension and therefore cannot overlap, as enforced by Constraints~\eqref{con:x-minus}--\eqref{con:separation}. Constraints~\eqref{con:minus-activation} deactivate the relative position variables whenever at least one of the corresponding boxes is not packed. 

\subsection{The Guillotine Container Loading Problem}
To make the recursive partitioning more precise, consider a pair \((\mathcal Q,\mathcal S)\), where \( \mathcal Q = [\underline{x},\overline{x}] \times [\underline{y},\overline{y}] \times [\underline{z},\overline{z}] \) and \(\mathcal S\) is the set of boxes contained in \(\mathcal Q\). For example, an \(x\)-cut at \(\kappa\in(\underline{x},\overline{x})\) does not intersect the interior of any box if
\[ \begin{aligned} &\bigl( (x_b,x_b+\hat{x}_b) \times (y_b,y_b+\hat{y}_b) \times (z_b,z_b+\hat{z}_b) \bigr) \cap \bigl( \{\kappa\} \times [\underline{y},\overline{y}] \times [\underline{z},\overline{z}] \bigr) = \emptyset \qquad  \text{ for all \(b \in \mathcal S\).} \end{aligned} \] 
Equivalently, every \(b\in\mathcal S\) satisfies \( x_b+\hat{x}_b\leq\kappa\) or \(x_b\geq\kappa. \) The cut induces the subregions \[ \mathcal Q^- = [\underline{x},\kappa] \times [\underline{y},\overline{y}] \times [\underline{z},\overline{z}] \qquad \text{ and } \qquad \mathcal Q^+ = [\kappa,\overline{x}] \times [\underline{y},\overline{y}] \times [\underline{z},\overline{z}], \] with the corresponding box sets \[ \mathcal S^- = \left\{ b\in\mathcal S: x_b+\hat{x}_b\leq\kappa \right\}, \qquad \mathcal S^+ = \left\{ b\in\mathcal S: x_b\geq\kappa \right\}. \] Since the cut does not intersect the interior of any box, $\mathcal S^-$ and $\mathcal S^+$ form a partition of \(\mathcal S\).
The cut is valid if both \(\mathcal S^-\) and \(\mathcal S^+\) are non-empty. Cuts orthogonal to the \(y\)- and \(z\)-axes, together with their induced subregions and box sets, are defined analogously.
\medskip

\noindent
A packing is guillotine separable if this procedure can be applied recursively until every terminal subregion contains at most one box. This property is enforced by the solution representation and is therefore not included in the Mixed Integer Nonlinear Program (MINLP).

\subsection{Further Practical Constraints}\label{ssec:practical}

\subsubsection{Orientation}\label{sssec:orientation}
The orientation constraint specifies the set of admissible rotations for each box. Since boxes must be placed orthogonally, each box \(b\) can only assume one of the up to six axis-aligned orientations obtained by permuting its dimensions \((l_b,w_b,h_b)\). Let \(\mathcal{O}\) denote the set of all six possible orthogonal orientations. Let \((l_{b}^{\mathscr o}, w_{b}^{\mathscr o}, h_{b}^{\mathscr o})\) denote the length, width, and height of the box after rotating it according to orientation \( \mathscr o\in \mathcal{O}\). For each box
\(b \in B\), a subset \(\emptyset \neq  \mathcal O_b \subseteq \mathcal{O}\) defines the orientations that are permitted for that box. Let \(r_b^{\mathscr o}\) indicate whether box \(b\) is packed in orientation \(\mathscr o\). Then \(\sum_{\mathscr o\in \mathcal O_b}r_b^{\mathscr o}=u_b\) ensures that exactly one admissible orientation is selected for each packed box, while no orientation is assigned to an unpacked box, as defined by Constraint~\eqref{con:orientation-selection}. Further, the \(x\)-dimension of a packed box is given by \(\hat{x}_b=\sum_{\mathscr o\in \mathcal O_b}l_b^{\mathscr o} r_b^{\mathscr o}\) and analogously for the other dimensions, as modeled by Constraints~\eqref{con:oriented-length}--\eqref{con:oriented-height}.

\subsubsection{Support} 
For a packed box \(b\in B\), support may be provided by the container floor or by boxes located directly beneath it, within a support gap \(g\). The footprint of \(b\), that is, the projection of its occupied space onto the \(xy\)-plane, is \( \mathcal A_b =[x_b,x_b+\hat{x}_b]\times[y_b,y_b+\hat{y}_b]\). Constraint~\eqref{con:bottom-area} defines its area as \[ A_b=\sum_{\mathscr o\in \mathcal O_b}a_b^{\mathscr o} r_b^{\mathscr o} = \begin{cases} \hat{x}_b\hat{y}_b, & \text{if \(b\) is packed},\\ 0, & \text{otherwise}, \end{cases} \] where \(a_b^{\mathscr o}=l_b^{\mathscr o} w_b^{\mathscr o}\). Together with the orientation-selection Constraint~\eqref{con:orientation-selection}, this ensures that \(A_b\) equals the bottom area of \(b\) if it is packed and zero otherwise. For distinct boxes \(b,c\in B\), the binary variable \(q_{bc}\) indicates whether the support contribution from \(c\) to \(b\) is activated. Constraints~\eqref{con:support-below} and \eqref{con:support-gap} permit \(q_{bc}=1\) only if \( z_b-g\leq z_c+\hat{z}_c\leq z_b, \) while Constraint~\eqref{con:support-activation} requires both boxes to be packed. The support gap \(g\) is smaller than the smallest box dimension, ensuring that only boxes directly beneath \(b\) may contribute support. Moreover, \(q_{bc}\) and \(q_{cb}\) cannot both equal one: by Constraints~\eqref{con:support-below} and \eqref{con:support-activation}, this would require two packed boxes with \(z_c+\hat{z}_c\leq z_b\) and \(z_b+\hat{z}_b\leq z_c\), which is impossible because \(\hat{z}_b,\hat{z}_c>0\). Hence, \(q_{bc}+q_{cb}\leq 1\) for all distinct \(b,c\in B\).
\medskip

\noindent
Let \(s_{bc}\geq 0\) denote the support area credited to \(b\) by \(c\). Apart from its upper bounds, \(s_{bc}\) appears only on the left-hand side of the \(\geq\)-Constraint~\eqref{con:minimum-support}, so increasing \(s_{bc}\) up to its upper bound never violates a constraint. Hence, it suffices to bound \(s_{bc}\) from above. Constraints~\eqref{con:support-overlap-upper} and \eqref{con:support-indicator-upper}, together with the overlap bounds described below, ensure \[ s_{bc}\leq \begin{cases} \operatorname{area}(\mathcal A_b\cap \mathcal A_c), & \text{if \(q_{bc}=1\)},\\ 0, & \text{otherwise}. \end{cases} \] Similarly, \(q_{b0}\) indicates whether the container floor supports \(b\), and \(s_{b0}\geq 0\) denotes the corresponding support area. Constraints~\eqref{con:floor-support-height} and \eqref{con:floor-support-activation} require \(b\) to be packed and located at most \(g\) above the floor. Constraints~\eqref{con:floor-support-area-upper} and \eqref{con:floor-support-indicator-upper} ensure \[ s_{b0}\leq \begin{cases} A_b, & \text{if \(q_{b0}=1\)},\\ 0, & \text{otherwise}. \end{cases} \] The support area credited to \(b\) is \[ S_b=s_{b0}+\sum_{c\in B\setminus\{b\}}s_{bc}. \] By these bounds, \(S_b\) never exceeds the supported area of \(b\), which equals \(A_b\) if \(b\) is packed and \(z_b\leq g\), and otherwise the sum of \(\operatorname{area}(\mathcal A_b\cap\mathcal A_c)\) over all packed boxes \(c\neq b\) with \(z_b-g\leq z_c+\hat{z}_c\leq z_b\). Constraint~\eqref{con:minimum-support} requires \( S_b\geq\sigma_{\min}A_b, \) that is, at least a fraction \(\sigma_{\min}\) of the bottom area of a packed box must be supported. Since \(A_b=0\) for an unpacked box, the constraint is then automatically satisfied.
\medskip

\noindent
To simplify the notation, let \( \mathcal{P}=\{(b,c)\in B\times B:b<c\}. \)
It remains to bound the footprint overlap from above, which is only needed if \(q_{bc}=1\) or \(q_{cb}=1\). Since \(\operatorname{area}(\mathcal A_b\cap\mathcal A_c)\) is symmetric in \(b\) and \(c\), the corresponding auxiliary variables are only introduced for pairs \((b,c)\in\mathcal P\), and Constraint~\eqref{con:support-overlap-upper} bounds both \(s_{bc}\) and \(s_{cb}\) by \(A_{bc}\). Constraints~\eqref{con:x-right-min-b} and \eqref{con:x-right-min-c} impose \(\overline{x}_{bc}\leq\min\{x_b+\hat{x}_b,x_c+\hat{x}_c\}\), and Constraints~\eqref{con:x-left-max-b} and \eqref{con:x-left-max-c} impose \(\underline{x}_{bc}\geq\max\{x_b,x_c\}\). Constraints~\eqref{con:y-right-min-b}, \eqref{con:y-right-min-c}, \eqref{con:y-left-max-b}, and \eqref{con:y-left-max-c} impose the analogous bounds on \(\overline{y}_{bc}\) and \(\underline{y}_{bc}\). Constraints~\eqref{con:x-overlap-nonnegative} and \eqref{con:x-overlap-upper-positive} require \[ 0\leq\ell_{bc}^x\leq\overline{x}_{bc}-\underline{x}_{bc}+L\bigl(1-q_{bc}-q_{cb}\bigr), \] and Constraints~\eqref{con:y-overlap-nonnegative} and \eqref{con:y-overlap-upper-positive} impose the analogous bounds on \(\ell_{bc}^y\), with \(W\) in place of \(L\). Since \(q_{bc}+q_{cb}\leq 1\), the factor \(1-q_{bc}-q_{cb}\) is binary. If \(q_{bc}=1\) or \(q_{cb}=1\), this factor is zero, and \[ 0\leq\ell_{bc}^x\leq\min\{x_b+\hat{x}_b,x_c+\hat{x}_c\}-\max\{x_b,x_c\}. \] Thus, the projections of \(\mathcal A_b\) and \(\mathcal A_c\) onto the \(x\)-axis intersect, and \(\ell_{bc}^x\) is at most the length of their intersection. The same holds for \(\ell_{bc}^y\). Otherwise, the factor is one, and the constraints admit \(\ell_{bc}^x=\ell_{bc}^y=0\); for example, \(\overline{x}_{bc}=\min\{x_b+\hat{x}_b,x_c+\hat{x}_c\}\geq 0\) and \(\underline{x}_{bc}=\max\{x_b,x_c\}\leq L\) yield a nonnegative right-hand side, and analogously in the \(y\)-direction. Finally, Constraint~\eqref{con:footprint-overlap-area} sets \( A_{bc}=\ell_{bc}^x\ell_{bc}^y. \) Because both factors are nonnegative, \(A_{bc}\leq\operatorname{area}(\mathcal A_b\cap\mathcal A_c)\) whenever \(q_{bc}=1\) or \(q_{cb}=1\).
\medskip

\noindent
Conversely, consider a packing in which the supported area of every packed box \(b\) is at least \(\sigma_{\min}A_b\). Set \(q_{b0}=1\) if \(b\) is packed and \(z_b\leq g\), and set \(q_{bc}=1\) if both boxes are packed, \(z_b-g\leq z_c+\hat{z}_c\leq z_b\), and \(\mathcal A_b\cap\mathcal A_c\neq\emptyset\). Choosing \(\overline{x}_{bc},\underline{x}_{bc},\overline{y}_{bc},\underline{y}_{bc}\) equal to the respective minima and maxima, \(\ell_{bc}^x\) and \(\ell_{bc}^y\) equal to the lengths of the intersections of the projections (zero if these are empty), and all \(s\)-variables equal to their upper bounds yields \(S_b\) equal to the supported area of \(b\), so all support constraints are satisfied. Hence, although the support areas are only bounded from above, the support constraints admit exactly those packings in which at least a fraction \(\sigma_{\min}\) of the bottom area of every packed box is supported, and apart from \(q_{bc}\), no binary variables are needed to bound the overlap areas. The product \(A_{bc}=\ell_{bc}^x\ell_{bc}^y\) is the only nonlinear term and makes the formulation a mixed-integer nonlinear program.

\subsubsection{Maximum Weight}\label{sss:weight}
The maximum-weight constraint can be stated as 
\( \sum_{b\in B} u_b m_{b} \leq M_{\max}.\) Accordingly, Constraint~\eqref{con:max-weight} ensures that the total weight of the packed boxes does not exceed the permissible cargo-weight limit.

\subsubsection{Axle Load}\label{sss:axle}
The following derivation of the axle-load constraints follows \citet{Ramos2018}, with minor changes in notation and presentation.
We consider a rigid vehicle whose front axle is the steering axle and whose
rear axle is the driving axle. The following assumes that the center of gravity of each box coincides with its geometric center.  Let \(U\) denote the unladen vehicle weight,
\(\mathrm{TWB}\) the wheelbase, \(H_u\) the longitudinal position of the center of gravity of the unladen vehicle, \(F_{\max}\) and \(R_{\max}\) the
maximum front and rear axle loads, and \(\psi_{\mathrm{steer}}\) and \(\psi_{\mathrm{drive}}\) the minimum loads on the steering and driving axle, respectively, as fractions of the
total weight of vehicle and cargo. Longitudinal vehicle positions, such as
\(H_u\), are measured from the front axle towards the rear. The cargo bay
starts at distance \(D\) behind the front axle, so a point with container
coordinate \(x\) lies at distance \(D+x\) behind the front axle.
\medskip

\noindent
Let \(M_c=\sum_{b\in B} m_{b}u_b\) denote the total weight of the packed
cargo. Whenever at least one box is packed, the longitudinal and transverse
coordinates of the cargo center of gravity are given by
\[
x^{\mathrm{cog}} = \frac{\sum_{b\in B} m_{b}u_b \left(x_b+\frac{\hat{x}_b}{2}\right)}{M_c}
\qquad\text{and}\qquad
y^{\mathrm{cog}} = \frac{\sum_{b\in B} m_{b}u_b \left(y_b+\frac{\hat{y}_b}{2}\right)}{M_c},
\]
respectively. The admissible location of the cargo center of gravity
depends on the total cargo weight \(M_c\).
\medskip

\noindent
A moment balance about the front axle yields the rear and front axle loads
\[
R = \frac{UH_u + M_c\,\bigl(D+x^{\mathrm{cog}}\bigr)}{\mathrm{TWB}},
\qquad F = U + M_c - R .
\]
The vehicle requires 
\begin{align}
F \le F_{\max}, \qquad R \le R_{\max}, \qquad
F \ge \psi_{\mathrm{steer}}(U+M_c), \qquad R \ge \psi_{\mathrm{drive}}(U+M_c).
\label{eq:axle-requirements}
\end{align}

\noindent
For \(M_c>0\), solving these inequalities for \(x^{\mathrm{cog}}\) and accounting for the fact that the cargo center of gravity necessarily lies inside the container yields the admissible longitudinal interval \([\underline X(M_c),\overline X(M_c)]\) with
\begin{align}
\underline X(M_c) &= \max \Bigg\{ 0,\,
  \frac{\mathrm{TWB}(M_c+U-F_{\max})-UH_u}{M_c} -D,\,
  \frac{\psi_{\mathrm{drive}}\mathrm{TWB}(M_c+U)-UH_u}{M_c} -D \Bigg\}, \\
\overline X(M_c) &= \min \Bigg\{ L,\,
  \frac{\mathrm{TWB}R_{\max}-UH_u}{M_c} -D,\,
  \frac{\mathrm{TWB}(1-\psi_{\mathrm{steer}})(M_c+U)-UH_u}{M_c} -D \Bigg\}.
\end{align}\smallskip

\noindent
For \(M_c=0\), the requirements~\eqref{eq:axle-requirements} concern the
unladen vehicle alone, with \(R=UH_u/\mathrm{TWB}\) and
\(F=U-UH_u/\mathrm{TWB}\). We assume that the unladen vehicle satisfies them,
i.e., 
    \[
    U - \frac{UH_u}{\mathrm{TWB}} \le F_{\max}, \qquad
    \frac{UH_u}{\mathrm{TWB}} \le R_{\max}, \qquad
    U - \frac{UH_u}{\mathrm{TWB}} \ge \psi_{\mathrm{steer}}U, \qquad
    \frac{UH_u}{\mathrm{TWB}} \ge \psi_{\mathrm{drive}}U.
    \]\smallskip
For the transverse direction, let \(T_w\) denote the track width of the
vehicle and \(\mathrm{LTR}_{\max}\) the maximum admissible load-transfer
ratio. We assume that the container and the center of gravity of the
unladen vehicle are centered laterally, and we use the static load-transfer
ratio \(\mathrm{LTR}=2\varepsilon/T_w\), where
\[
\varepsilon = \frac{M_c\,\bigl(y^{\mathrm{cog}}-W/2\bigr)}{M_c+U}
\]
denotes the lateral offset of the combined center of gravity of vehicle and
cargo. Recall that \(W\) is the width of the container. For \(M_c>0\), the requirement \(|\mathrm{LTR}|\le\mathrm{LTR}_{\max}\)
is equivalent to \(\bigl|y^{\mathrm{cog}}-W/2\bigr| \le \Delta_y(M_c)\) with
\begin{align}
\Delta_y(M_c) = \frac{\mathrm{LTR}_{\max}\, T_w\, (M_c+U)}{2M_c}.
\end{align}
Together with the bounds implied by the container dimensions, this yields the admissible transverse interval \([\underline Y(M_c),\overline Y(M_c)]\) with
\begin{align}
\underline Y(M_c) &= \max\left\{ 0,\, \frac{W}{2}-\Delta_y(M_c) \right\}, \\
\overline Y(M_c)  &= \min\left\{ W,\, \frac{W}{2}+\Delta_y(M_c) \right\}.
\end{align}

\noindent
A packing with at least one packed box is feasible only if the cargo center
of gravity lies within both admissible intervals, i.e.,
\[
\underline X(M_c) \le x^{\mathrm{cog}} \le \overline X(M_c)
\qquad\text{and}\qquad
\underline Y(M_c) \le y^{\mathrm{cog}} \le \overline Y(M_c).
\]

\noindent
In the MINLP formulation, Constraint~\eqref{con:cargo-weight} defines \(M_c\) as the total weight of the packed cargo. Constraints~\eqref{con:longitudinal-moment} and \eqref{con:transverse-moment} define the longitudinal and transverse first moments \[ G_x=\sum_{b\in B}m_b\left(x_b+\frac{\hat{x}_b}{2}\right) \qquad\text{and}\qquad G_y=\sum_{b\in B}m_b\left(y_b+\frac{\hat{y}_b}{2}\right), \] respectively. Whenever \(M_c>0\), these quantities satisfy \(G_x=M_c x^{\mathrm{cog}}\) and \(G_y=M_c y^{\mathrm{cog}}\). Constraints~\eqref{con:cog-x-lower-front} and \eqref{con:cog-x-lower-driving} impose the lower longitudinal bounds arising from the maximum front-axle load and the minimum driving-axle load, respectively. Constraint~\eqref{con:cog-x-upper-container} emphasizes that the longitudinal cargo center of gravity does not lie beyond the container, while Constraints~\eqref{con:cog-x-upper-rear} and \eqref{con:cog-x-upper-steering} impose the upper bounds arising from the maximum rear-axle load and the minimum steering-axle load, respectively. In the transverse direction, Constraints~\eqref{con:cog-y-lower-transfer} and \eqref{con:cog-y-upper-transfer} enforce the maximum admissible load-transfer ratio. Constraint~\eqref{con:cog-y-upper-container}, together with the non-negativity of \(G_y\), emphasizes that the transverse cargo center of gravity lies within the container. The bounds imposed by the container dimensions are included for
completeness but are automatically satisfied because every packed
box lies entirely within the container.

\subsubsection{Priorities}\label{sss:priorities} 
Let \(V_p \coloneqq \sum_{b \in B, p_b = p} u_b v_b\) be the total volume of the packed boxes having priority \(p\), as computed in Constraint~\eqref{con:priority-volume}.
 The lexicographic ordering of  \((V_P, V_{P-1}, \dots, V_1)\) ensures that maximizing the packed volume of a higher-priority level always takes precedence over maximizing the packed volume of any lower-priority level. This lexicographic objective can be represented by maximizing
 \[ \overline{V}^{P-1}V_P + \overline{V}^{P-2}V_{P-1} + \cdots + \overline{V}V_2 + V_1,\]
where \(\overline{V}\) is an upper bound on the total volume of all packed boxes, e.g., \( \overline V\coloneqq \sum_{b\in B}v_b+1, \) as modeled in the Objective~\eqref{obj:lexicographic-priority}.
Alternatively, one may optimize the priority levels sequentially, maximizing \(V_P\) first, then \(V_{P-1}\) while preserving the optimal value of \(V_P\), and continuing analogously for the remaining levels.
Constraint~\eqref{con:highest-priority-required} requires every box having the highest priority level \(P\) to be packed. 

\subsubsection{Stacking}
Two boxes are considered to be stacked directly on top of each other if the upper surface of the lower box lies within the support gap \(g\) below the lower surface of the upper box and their footprints overlap. To this end, let \(\mathcal N \subseteq \{(b, c) \in B \times B: b\neq c\}\) denote the set of forbidden stacking pairs, where \((b, c)\in\mathcal N\) indicates that  box  \(c\) is not allowed to be stacked directly on top of box \(b\). This specification also determines whether boxes of the same type may be stacked on one another.
\medskip

\noindent
For every \((b, c)\in\mathcal N\), box \(c\) must not be stacked
directly on top of box \(b\). 
 That is, \(b\) and \(c\) must be separated in the
\(x\)- or \(y\)-direction, or the top face of \(b\) must lie outside the
support-gap interval \([z_c-g,\,z_c]\) below \(c\). Hence, at least one of the
following conditions must hold:
\begin{align*}
&& x_b+\hat{x}_b &\leq x_c, & x_c+\hat{x}_c &\leq x_b, &&\\
&& y_b+\hat{y}_b &\leq y_c, & y_c+\hat{y}_c &\leq y_b, &&\\
&& z_b+\hat{z}_b &< z_c-g,  & z_b+\hat{z}_b &> z_c. &&
\end{align*}

\noindent
Constraints~\eqref{con:stacking-z-below-gap} and \eqref{con:stacking-z-above-bottom}, together with Constraint~\eqref{con:forbidden-stacking-disjunction}, model this disjunction. Constraints~\eqref{con:stacking-z-below-gap} and \eqref{con:stacking-z-above-bottom} ensure that the upper surface of \(b\) lies strictly below or strictly above the support-gap interval of \(c\), respectively. Constraint~\eqref{con:forbidden-stacking-disjunction} requires at least one of these six conditions to hold whenever both boxes are packed. Constraints~\eqref{con:stacking-minus-activation} and \eqref{con:stacking-plus-activation} deactivate the corresponding binary variables whenever at least one of the two boxes is not packed.
\medskip

\noindent
 Fragile cargo can be modeled by prohibiting non-fragile boxes from being placed above a fragile box, i.e., \(\{(b, c) \in B \times B : b \text{ is fragile,  } c \text{ is not fragile}\} \subseteq \mathcal N\).
Furthermore, a box \(b\) is strictly fragile if \(\{(b, c) : c \in B \setminus \{b\}\} \subseteq \mathcal N\).

\subsubsection{Positioning} 
We define two positioning relations \( \mathcal R_x,\mathcal R_z \subseteq \{(b,c)\in B\times B:b\neq c\}. \) A pair \((b,c)\in\mathcal R_x\) indicates that box \(c\) must be placed at least as close to the container door at \(x=L\) as box \(b\). Hence, if both boxes are packed, their rear faces must satisfy \( x_b+\hat{x}_b\leq x_c+\hat{x}_c. \) Constraint~\eqref{con:positioning-x} enforces this longitudinal positioning relation whenever both boxes are packed. Similarly, a pair \((b,c)\in\mathcal R_z\) indicates that box \(c\) must be placed at least as close to the container ceiling as box \(b\). Thus, if both boxes are packed, their upper faces must satisfy \( z_b+\hat{z}_b\leq z_c+\hat{z}_c. \) Constraint~\eqref{con:positioning-z} enforces this vertical positioning relation whenever both boxes are packed.

\subsection{Mixed-Integer Nonlinear Programming Formulation}\label{MILP:ssec}
For convenience, we first define the following quantities. Let \( \overline A\coloneqq LW, \) which is the area of the container floor and an upper bound on any support that a box can receive.
Because all box coordinates and oriented dimensions, as well as the support gap \(g\), are integer-valued, the strict inequalities in the definition of forbidden stacking can be represented exactly. In particular, \( z_b+\hat z_b<z_c-g \Longleftrightarrow z_b+\hat z_b\leq z_c-g-1, \) and \( z_b+\hat z_b>z_c \Longleftrightarrow z_b+\hat z_b\geq z_c+1. \)
\medskip

\noindent
 The Single Container Loading Problem without guillotine constraints can be formulated as follows. For summaries of the instance data, derived quantities, and auxiliary variables, see Tables~\ref{tab:instance-data}, \ref{tab:derived-quantities}, and \ref{tab:model-variables}, respectively.
\medskip

\noindent
The following formulation is a mixed-integer nonlinear program because the bound on the support-overlap area contains the bilinear term \(A_{bc}=\ell^x_{bc}\ell^y_{bc}\). All remaining constraints are linear. Although the auxiliary variables \(V_p\) and  \(A_b\) assume integer values, they are modeled as continuous variables to avoid introducing unnecessary integrality restrictions.

\begingroup
\allowdisplaybreaks

\begin{align} \max \quad & \overline{V}^{P-1}V_P + \overline{V}^{P-2}V_{P-1} + \cdots + \overline{V}V_2 + V_1 \label{obj:lexicographic-priority} \\[0.5em]
\text{s.t.}\quad 
& x_b+\hat{x}_b\leq Lu_b, && \forall b\in B, \label{con:x-containment}\\
& y_b+\hat{y}_b\leq Wu_b, && \forall b\in B, \label{con:y-containment}\\
& z_b+\hat{z}_b\leq Hu_b, && \forall b\in B, \label{con:z-containment}\\[0.5em]
& x_b+\hat{x}_b \leq x_c+L\bigl(1-\delta_{bc}^{x}\bigr), && \forall b,c\in B:\ b\neq c, \label{con:x-minus}\\
& y_b+\hat{y}_b \leq y_c+W\bigl(1-\delta_{bc}^{y}\bigr), &&  \forall b,c\in B:\ b\neq c, \label{con:y-minus}\\
& z_b+\hat{z}_b \leq z_c+H\bigl(1-\delta_{bc}^{z}\bigr), &&  \forall b,c\in B:\ b\neq c, \label{con:z-minus}\\
& \delta_{bc}^{x}+\delta_{cb}^{x} +\delta_{bc}^{y}+\delta_{cb}^{y} +\delta_{bc}^{z}+\delta_{cb}^{z} \geq u_b+u_c-1, &&  \forall (b,c) \in \mathcal P, \label{con:separation}\\
& \delta_{bc}^{d}\leq u_b,\qquad \delta_{bc}^{d}\leq u_c, && \rule{-2cm}{0mm} \forall b,c\in B:\ b\neq c,\; d\in\{x,y,z\}, \label{con:minus-activation}
\end{align}

\paragraph{Priority Constraints}
\begin{align}
& V_p =\sum_{\substack{b\in B:\\ p_b=p}}v_bu_b, && \forall p\in\{1,\ldots,P\}, \label{con:priority-volume}\\
& u_b=1, && \forall b\in B:\ p_b=P, \label{con:highest-priority-required} 
\end{align}

\paragraph{Orientation Constraints} 
\begin{align}
& \sum_{\mathscr o\in \mathcal O_b}r_b^{\mathscr o}=u_b, && \forall b\in B, \label{con:orientation-selection}\\ 
& \hat x_b=\sum_{\mathscr o\in \mathcal O_b}l_b^{\mathscr o} r_b^{\mathscr o}, && \forall b\in B, \label{con:oriented-length}\\ 
& \hat y_b=\sum_{\mathscr o\in \mathcal O_b}w_b^{\mathscr o} r_b^{\mathscr o}, && \forall b\in B, \label{con:oriented-width}\\
& \hat z_b=\sum_{\mathscr o\in \mathcal O_b}h_b^{\mathscr o} r_b^{\mathscr o}, && \forall b\in B, \label{con:oriented-height}
\end{align}

\paragraph{Support Constraints}
\begin{align}
& A_b =\sum_{\mathscr o\in \mathcal{O}_{b}}a_{b}^{\mathscr o}r_{b}^{\mathscr o}, && \forall b\in B, \label{con:bottom-area}\\
& z_c+\hat{z}_c \leq z_b+H(1-q_{bc}), && \forall b,c\in B:\ b\neq c, \label{con:support-below}\\
& z_c+\hat{z}_c \geq z_b-g-H(1-q_{bc}), && \forall b,c\in B:\ b\neq c, \label{con:support-gap}\\
& q_{bc}\leq u_b,\qquad q_{bc}\leq u_c, && \forall b,c\in B:\ b\neq c, \label{con:support-activation}\\[0.5em]
& s_{bc}\leq A_{bc},\qquad s_{cb}\leq A_{bc}, && \forall (b,c)\in\mathcal P, \label{con:support-overlap-upper}\\
& s_{bc}\leq \overline A\, q_{bc}, && \forall b,c\in B:\ b\neq c, \label{con:support-indicator-upper}\\
& z_b\leq g+H(1-q_{b0}), && \forall b\in B, \label{con:floor-support-height}\\ & q_{b0}\leq u_b, && \forall b\in B, \label{con:floor-support-activation}\\
& s_{b0}\leq A_b, && \forall b\in B, \label{con:floor-support-area-upper}\\
& s_{b0}\leq \overline A q_{b0}, && \forall b\in B, \label{con:floor-support-indicator-upper}\\
& s_{b0} +\sum_{c\in B\setminus\{b\}}s_{bc} \geq \sigma_{\min} A_b, && \forall b\in B, \label{con:minimum-support}
\end{align}

\begin{align} 
& A_{bc}=\ell_{bc}^x\ell_{bc}^y, && \forall (b,c)\in\mathcal P, \label{con:footprint-overlap-area}\\
& \overline{x}_{bc}\leq x_b+\hat{x}_b, && \forall (b,c)\in\mathcal P, \label{con:x-right-min-b}\\
& \overline{x}_{bc}\leq x_c+\hat{x}_c, &&\forall (b,c)\in\mathcal P, \label{con:x-right-min-c}\\
& \overline{y}_{bc}\leq y_b+\hat{y}_b, && \forall (b,c)\in\mathcal P, \label{con:y-right-min-b}\\
& \overline{y}_{bc}\leq y_c+\hat{y}_c, && \forall (b,c)\in\mathcal P,\label{con:y-right-min-c}\\
& \underline{x}_{bc}\geq x_b, && \forall (b,c)\in\mathcal P, \label{con:x-left-max-b}\\
& \underline{x}_{bc}\geq x_c, && \forall (b,c)\in\mathcal P, \label{con:x-left-max-c}\\
& \underline{y}_{bc}\geq y_b, && \forall (b,c)\in\mathcal P, \label{con:y-left-max-b}\\
& \underline{y}_{bc}\geq y_c, && \forall (b,c)\in\mathcal P, \label{con:y-left-max-c}\\
& \ell_{bc}^x\geq 0, && \forall (b,c)\in\mathcal P, \label{con:x-overlap-nonnegative}\\
& \ell_{bc}^x\leq \overline{x}_{bc}-\underline{x}_{bc}+L\bigl(1-q_{bc}-q_{cb}\bigr), && \forall (b,c)\in\mathcal P, \label{con:x-overlap-upper-positive}\\
& \ell_{bc}^y\geq 0, && \forall (b,c)\in\mathcal P, \label{con:y-overlap-nonnegative}\\
& \ell_{bc}^y\leq \overline{y}_{bc}-\underline{y}_{bc}+W\bigl(1-q_{bc}-q_{cb}\bigr), && \forall (b,c)\in\mathcal P, \label{con:y-overlap-upper-positive}
\end{align}

\paragraph{Stacking Constraints}
\begin{align} 
& z_b+\hat{z}_b \leq z_c-g-1 +(H+g+1)\bigl(1-\gamma_{bc}^{z-}\bigr), & \forall (b,c)\in\mathcal N, \label{con:stacking-z-below-gap}\\ & z_b+\hat{z}_b \geq z_c+1 -(H+1)\bigl(1-\gamma_{bc}^{z+}\bigr), & \forall (b,c)\in\mathcal N, \label{con:stacking-z-above-bottom}\\
& \delta_{bc}^{x}+\delta_{cb}^{x}+\delta_{bc}^{y}+\delta_{cb}^{y}+\gamma_{bc}^{z-}+\gamma_{bc}^{z+} \geq u_b+u_c-1, & \forall (b,c)\in\mathcal N, \label{con:forbidden-stacking-disjunction}\\
& \gamma_{bc}^{z-}\leq u_b,\qquad \gamma_{bc}^{z-}\leq u_c, & \rule{-2cm}{0mm}\forall (b,c)\in\mathcal N, \label{con:stacking-minus-activation}\\
& \gamma_{bc}^{z+}\leq u_b,\qquad \gamma_{bc}^{z+}\leq u_c, & \rule{-2cm}{0mm}\forall (b,c)\in\mathcal N, \label{con:stacking-plus-activation}
\end{align}

\paragraph{Positioning Constraints}
\begin{align}
& x_b+\hat x_b \leq x_c+\hat x_c+L(2-u_b-u_c), && \forall (b,c)\in\mathcal R_x, \label{con:positioning-x}\\ & z_b+\hat z_b \leq z_c+\hat z_c+H(2-u_b-u_c), && \forall (b,c)\in\mathcal R_z, \label{con:positioning-z} 
\end{align}

\paragraph{Maximum-Weight Constraint} 
\begin{align}
& \sum_{b\in B}m_bu_b\leq M_{\max}, \label{con:max-weight}
\end{align}

\paragraph{Axle-Load Constraints} 
\begin{align} 
    & M_c=\sum_{b\in B}m_bu_b, \label{con:cargo-weight}\\
    & G_x=\sum_{b\in B}m_b \left(x_b+\frac{\hat x_b}{2}\right), \label{con:longitudinal-moment}\\ 
    & G_y=\sum_{b\in B}m_b \left(y_b+\frac{\hat y_b}{2}\right), \label{con:transverse-moment}\\[0.5em]
    & G_x \geq \mathrm{TWB} \bigl(M_c+U-F_{\max}\bigr) -UH_u-DM_c, && \label{con:cog-x-lower-front}\\
    & G_x \geq \psi_{\mathrm{drive}}\mathrm{TWB}(M_c+U) -UH_u-DM_c, && \label{con:cog-x-lower-driving}\\
    & G_x \leq LM_c, && \label{con:cog-x-upper-container}\\
    & G_x \leq \mathrm{TWB}R_{\max} -UH_u-DM_c, && \label{con:cog-x-upper-rear}\\
    & G_x \leq \mathrm{TWB}(1-\psi_{\mathrm{steer}})(M_c+U) -UH_u-DM_c, && \label{con:cog-x-upper-steering}\\[0.5em]
    & G_y \geq \frac{W}{2}M_c - \frac{\mathrm{LTR}_{\max}T_w}{2}(M_c+U), && \label{con:cog-y-lower-transfer}\\
    & G_y \leq WM_c, && \label{con:cog-y-upper-container}\\
    & G_y \leq \frac{W}{2}M_c + \frac{\mathrm{LTR}_{\max}T_w}{2}(M_c+U), && \label{con:cog-y-upper-transfer}
\end{align}

\paragraph{Domains} 
\begin{align}
    & x_b,y_b,z_b\in\mathbb Z_{\geq 0}, && \forall b\in B, \label{con:coordinate-domains}\\ 
    & \hat x_b,\hat y_b,\hat z_b\in\mathbb Z_{\geq 0}, && \forall b\in B, \label{con:dimension-domains}\\
    & u_b\in\{0,1\}, && \forall b\in B, \label{con:selection-domain}\\
    & r_b^{\mathscr o}\in\{0,1\}, && \forall b\in B,\ \mathscr o\in \mathcal O_b, \label{con:orientation-domain}\\ 
    & \delta_{bc}^{d} \in\{0,1\}, &&  \forall b,c\in B:\ b\neq c,\ d\in\{x,y,z\}, \label{con:relative-position-domains}\\ 
    & q_{bc}\in\{0,1\}, && \forall b,c\in B:\ b\neq c, \label{con:support-domain}\\
    & q_{b0}\in\{0,1\}, && \forall b\in B, \label{con:floor-support-domain}\\
    & A_b,  s_{b0}\in\mathbb R_{\geq 0}, && \forall b\in B, \label{con:support-variable-domains}\\ 
    & s_{bc}\in\mathbb R_{\geq 0}, && \forall b,c\in B:\ b\neq c, \label{con:support-variable-domains2}\\ 
    & A_{bc},\ell_{bc}^x,\ell_{bc}^y\in\mathbb R_{\geq 0}, && \forall (b,c)\in\mathcal P, \label{con:support-footprint-domains}\\
    & \overline x_{bc},\underline x_{bc}, \overline y_{bc},\underline y_{bc}\in\mathbb R_{\geq 0}, && \forall (b,c)\in\mathcal P, \label{con:axle-load-intermediate-domains}\\ 
    & M_c,G_x,G_y\in\mathbb R_{\geq 0}, \label{con:axle-load-domains}\\ 
    & V_p\in\mathbb R_{\geq 0}, && \forall p\in\{1,\ldots,P\}, \label{con:priority-volume-domain}\\
    & \gamma_{bc}^{z-},\gamma_{bc}^{z+}\in\{0,1\}, && \forall (b,c)\in\mathcal N. \label{con:stacking-separation-domains}
\end{align}
\endgroup

\begin{small}
\renewcommand{\tabcolsep}{1mm}
\begin{longtable}
{>{\raggedright\arraybackslash}p{1.5cm} >{\raggedright\arraybackslash}p{4.6cm} >{\raggedright\arraybackslash}p{7.6cm}}
\caption{Sets, instance data, and fixed parameters used in the mathematical formulation.} \label{tab:instance-data}\\
\toprule \textbf{Symbol} & \textbf{Domain or definition} & \textbf{Meaning}\\
\midrule \endfirsthead \multicolumn{3}{c}{\tablename\ \thetable{} -- continued from previous page}\\
\toprule \textbf{Symbol} & \textbf{Domain or definition} & \textbf{Meaning}\\
\midrule \endhead \midrule \multicolumn{3}{r}{Continued on next page}\\
\endfoot \bottomrule \endlastfoot \(B\) & Finite set & Set of all individual boxes available for packing.\\[0.3em] 
\(l_b,w_b,h_b\) & \(\mathbb Z_{>0}\) & Original length, width, and height of box \(b\in B\). These dimensions are measured in integer multiples of a common unit.\\[0.3em] 
\(v_b\) & \(v_b=l_bw_bh_b\) & Volume of box \(b\in B\).\\[0.3em] \(m_b\) & \(\mathbb R_{>0}\) & Weight of box \(b\in B\).\\[0.3em] 
\(p_b\) & \(\{1,\ldots,P\}\) & Priority level of box \(b\in B\). A larger value represents a higher priority.\\[0.3em]
\(P\) & \(\mathbb Z_{>0}\) & Number of priority levels and the value of the highest priority level.\\[0.3em]
\(L,W,H\) & \(\mathbb Z_{>0}\) & Length, width, and height of the container, respectively.\\[0.3em]
\(\mathcal O\) & & Set of all axis-aligned orthogonal orientations obtainable by permuting the three dimensions of a box.\\[0.3em]
\(\mathcal O_b\) & \(\emptyset \neq \mathcal O_b\subseteq\mathcal O\) & Set of admissible orientations for box \(b\in B\).\\[0.3em] 
\(l_b^{\mathscr o},w_b^{\mathscr o},h_b^{\mathscr o}\) & \(\mathbb Z_{>0}\) & Length, width, and height of box \(b\) when placed in orientation \(\mathscr o\in \mathcal O_b\).\\[0.3em] 
\(a_b^{\mathscr o}\) & \(a_b^{\mathscr o}=l_b^{\mathscr o}w_b^{\mathscr o}\) & Bottom area of box \(b\) when placed in orientation \(\mathscr o\in \mathcal O_b\).\\[0.3em] 
\(\sigma_{\min}\) & \([0,1]\) & Minimum fraction of the bottom area of a packed box that must be supported.\\[0.3em]
\(g\) & \(\mathbb Z_{\geq 0}\) & Support-gap parameter. A lower box may contribute support when its upper surface lies at most a distance \(g\) below the lower surface of the supported box. Must be smaller than the smallest dimension of any box.\\[0.3em] 
\(M_{\max}\) & \(\mathbb R_{>0}\) & Maximum permissible total cargo weight in the container.\\[0.3em]
\(\mathcal N\) & \(\mathcal N \subseteq \{(b,c)\in B\times B:b\neq c\}\) & Set of forbidden ordered stacking pairs. If \((b,c)\in\mathcal N\), box \(c\) may not be stacked directly on top of box \(b\).\\[0.3em] \(\mathcal R_x\) & \(\mathcal R_x\subseteq \{(b,c)\in B\times B:b\neq c\}\) & Set of longitudinal positioning relations. If \((b,c)\in\mathcal R_x\), packed box \(c\) must be at least as close to the container door as packed box \(b\).\\[0.3em] 
\(\mathcal R_z\) & \(\mathcal R_z\subseteq \{(b,c)\in B\times B:b\neq c\}\) & Set of vertical positioning relations. If \((b,c)\in\mathcal R_z\), packed box \(c\) must be at least as close to the container ceiling as packed box \(b\).\\[0.3em] 
\(\mathcal P\) & \(\{(b,c)\in B\times B:b<c\}\) & Set containing one ordered representative of each unordered pair of distinct boxes, based on an arbitrary fixed total order on \(B\).\\[0.3em] 
\(U\) & \(\mathbb R_{>0}\) & Unladen weight of the vehicle. \\[0.3em]
\(\mathrm{TWB}\) & \(\mathbb R_{>0}\) & Wheelbase of the vehicle, that is, the distance between the front and rear axles. \\[0.3em] 
\(H_u\) & \(\mathbb R_{>0}\) & Longitudinal position of the center of gravity of the unladen vehicle, measured from the front axle towards the rear. \\[0.3em] 
\(D\) & \(\mathbb R_{\geq 0}\) & Distance from the front axle to the beginning of the cargo container. \\[0.3em] \(F_{\max}\) & \(\mathbb R_{>0}\) & Maximum permissible load on the front axle. \\[0.3em] 
\(R_{\max}\) & \(\mathbb R_{>0}\) & Maximum permissible load on the rear axle. \\[0.3em]
\(\psi_{\mathrm{steer}}\) & \([0,1]\) & Minimum required load on the steering axle as a fraction of the total vehicle and cargo weight. \\[0.3em]
\(\psi_{\mathrm{drive}}\) & \([0,1]\) & Minimum required load on the driving axle as a fraction of the total vehicle and cargo weight. \\[0.3em]
\(T_w\) & \(\mathbb R_{>0}\) & Track width of the vehicle. \\[0.3em] 
\(\mathrm{LTR}_{\max}\) & \(\mathbb R_{>0}\) & Maximum admissible absolute load-transfer ratio. \\[0.3em]
\(\overline A\) & \(\overline A=LW\) & Upper bound on the support area that a box can receive, chosen as the area of the container floor.\\[0.3em]
\(\overline V\) & \(\displaystyle\overline V=\sum_{b\in B}v_b+1\) & Upper bound used in the weighted objective to represent lexicographic maximization of the packed volumes at the different priority levels.\\ 
\end{longtable}
\end{small}

\begin{small}
\renewcommand{\tabcolsep}{1mm}
\begin{longtable}
{ >{\raggedright\arraybackslash}p{1.5cm} >{\raggedright\arraybackslash}p{4.6cm} >{\raggedright\arraybackslash}p{7.6cm} } 
\caption{Derived quantities used in the description of the mathematical formulation.} 
\label{tab:derived-quantities}\\
\toprule 
\textbf{Symbol} & \textbf{Definition} & \textbf{Meaning} \\ 
\midrule
\endfirsthead 
\multicolumn{3}{c}{\tablename\ \thetable{} -- continued from previous page}\\ \toprule \textbf{Symbol} & \textbf{Definition} & \textbf{Meaning} \\ \midrule \endhead \midrule \multicolumn{3}{r}{Continued on next page}\\
\endfoot 
\bottomrule
\endlastfoot 
$\mathcal A_b$ & $\begin{aligned} \mathcal A_b={}&[x_b,x_b+\hat{x}_b]\\
&{}\times[y_b,y_b+\hat{y}_b] \end{aligned}$ & Footprint of box $b$, that is, the projection of its occupied space onto the $xy$-plane. \\[0.3em]
$S_b$ & $\displaystyle S_b=s_{b0} +\sum_{c\in B\setminus\{b\}}s_{bc}$ & Total support area credited to box $b$ by the floor and the other boxes; never exceeds the supported area of $b$. \\[0.3em] 
$x^{\mathrm{cog}}$ & $\displaystyle x^{\mathrm{cog}}=\frac{G_x}{M_c}, \qquad M_c>0$ & Longitudinal coordinate of the center of gravity of the packed cargo. \\[0.3em] 
$y^{\mathrm{cog}}$ & $\displaystyle y^{\mathrm{cog}}=\frac{G_y}{M_c}, \qquad M_c>0$ & Transverse coordinate of the center of gravity of the packed cargo. \\[0.3em] 
$R$ & $\displaystyle R= \frac{UH_u+M_c\bigl(D+x^{\mathrm{cog}}\bigr)} {\mathrm{TWB}}$ & Resulting load on the rear axle, obtained from the moment balance about the front axle. \\[0.3em]
$F$ & $\displaystyle F=U+M_c-R$ & Resulting load on the front axle. \\[0.3em] 
$\varepsilon$ & $\displaystyle \varepsilon= \frac{M_c\bigl(y^{\mathrm{cog}}-W/2\bigr)} {M_c+U}$ & Lateral offset of the combined center of gravity of the vehicle and cargo from the vehicle centerline. \\[0.3em]
$\mathrm{LTR}$ & $\displaystyle \mathrm{LTR}=\frac{2\varepsilon}{T_w}$ & Static load-transfer ratio resulting from the lateral offset of the combined center of gravity. \\[0.3em] 
$\underline X(M_c)$ & $\displaystyle \max\left\{\begin{aligned} &0,\\ 
&\frac{\mathrm{TWB}(M_c+U-F_{\max})}{M_c}\\[-0.2em]
&\qquad{}-\frac{UH_u}{M_c}-D,\\[0.2em] &\frac{\psi_{\mathrm{drive}}\mathrm{TWB}(M_c+U)}{M_c}\\[-0.2em]
&\qquad{}-\frac{UH_u}{M_c}-D \end{aligned} \right\}$ & Lower admissible longitudinal position of the cargo center of gravity for $M_c>0$, considering the container boundary and the front- and driving-axle requirements. \\[6.3em]
$\overline X(M_c)$ & $\displaystyle \min\left\{\begin{aligned} &L,\\ &\mathrm{TWB}\frac{R_{\max}}{M_c}\\[-0.2em] 
&\qquad{}-\frac{UH_u}{M_c}-D,\\[0.2em] 
&\mathrm{TWB}(1-\psi_{\mathrm{steer}}) \frac{M_c+U}{M_c}\\[-0.2em]
&\qquad{}-\frac{UH_u}{M_c}-D \end{aligned} \right\}$ & Upper admissible longitudinal position of the cargo center of gravity for $M_c>0$, considering the container boundary and the rear- and steering-axle requirements. \\[6.3em]
$\Delta_y(M_c)$ & $\displaystyle \Delta_y(M_c)= \frac{\mathrm{LTR}_{\max}T_w(M_c+U)} {2M_c}, \quad M_c>0$ & Maximum permitted lateral deviation of the cargo center of gravity from the container centerline. \\[0.3em]
$\underline Y(M_c)$ & $\displaystyle \underline Y(M_c)= \max\left\{ 0,\frac{W}{2}-\Delta_y(M_c) \right\}$ & Lower admissible transverse position of the cargo center of gravity for $M_c>0$, considering the container boundary and the maximum load-transfer ratio. \\[0.3em]
$\overline Y(M_c)$ & $\displaystyle \overline Y(M_c)= \min\left\{ W,\frac{W}{2}+\Delta_y(M_c) \right\}$ & Upper admissible transverse position of the cargo center of gravity for $M_c>0$, considering the container boundary and the maximum load-transfer ratio. \\
\end{longtable}
\end{small}

\begin{small}
\renewcommand{\tabcolsep}{1mm}
\begin{longtable}
{ >{\raggedright\arraybackslash}p{1.5cm} >{\raggedright\arraybackslash}p{4.6cm} >{\raggedright\arraybackslash}p{7.6cm} } 
\caption{Optimization and auxiliary variables used in the mathematical formulation.} 
\label{tab:model-variables}\\
\toprule 
\textbf{Variable} & \textbf{Domain} & \textbf{Meaning} \\
\midrule \endfirsthead
\multicolumn{3}{c}{\tablename\ \thetable{} -- continued from previous page}\\
\toprule \textbf{Variable} & \textbf{Domain} & \textbf{Meaning} \\
\midrule \endhead \midrule \multicolumn{3}{r}{Continued on next page}\\ 
\endfoot \bottomrule \endlastfoot
$u_b$ & $\{0,1\}$ & Equals one if box $b\in B$ is packed and zero otherwise. \\[0.3em]
$x_b,y_b,z_b$ & $\mathbb{Z}_{\geq 0}$ & Coordinates of the lower-front-left corner of box $b$. For an unpacked box, these coordinates are fixed to zero by the containment constraints. \\[0.3em]
$r_{b}^{\mathscr o}$ & $\{0,1\}$ & Equals one if box $b$ is packed in orientation $\mathscr o\in \mathcal{O}_{b}$ and zero otherwise. \\[0.3em]
$\hat{x}_b,\hat{y}_b,\hat{z}_b$ & $\mathbb{Z}_{\geq 0}$ & Oriented length, width, and height of box $b$, determined by the selected orientation variables $r_{b}^{\mathscr o}$. They are zero when box $b$ is not packed. \\[0.3em] $\delta_{bc}^{d}$ & $\{0,1\}$ & For $b,c \in B: b \neq c$ and $d\in\{x,y,z\}$, implies that box $b$ precedes box $c$ in direction $d$. For example, $\delta_{bc}^{x}=1$ means that box $b$ lies entirely in front of box $c$. \\[0.3em] 
$V_p$ & $\mathbb R_{\geq 0}$ & Total packed volume of boxes having priority level $p\in\{1,\ldots,P\}$. \\[0.3em] $A_b$ & $\mathbb R_{\geq 0}$ & Bottom area of box $b$ in its selected orientation. It equals $\hat{x}_b\hat{y}_b$ for a packed box and zero for an unpacked box. \\[0.3em]
$q_{bc}$ & $\{0,1\}$ & Equals one if box $c$ is selected as a supporting box for box $b$; this is permitted only if both boxes are packed, the upper surface of $c$ lies in $[z_b-g,z_b]$, and the footprints of $b$ and $c$ intersect. \\[0.3em] 
$q_{b0}$ & $\{0,1\}$ & Equals one if the container floor is selected as a support for box $b$; this is permitted only if $b$ is packed and $z_b\leq g$. \\[0.3em]
$s_{bc}$ & $\mathbb{R}_{\geq 0}$ & Support area contributed by box $c$ to box $b$. It is at most the footprint overlap area $A_{bc}$ when $q_{bc}=1$ and is zero when $q_{bc}=0$. \\[0.3em]
$s_{b0}$ & $\mathbb{R}_{\geq 0}$ & Support area contributed by the container floor to box $b$. It is at most $A_b$ when $q_{b0}=1$ and is zero when $q_{b0}=0$. \\[0.3em]
$A_{bc}$ & $\mathbb{R}_{\geq 0}$ & Product $\ell_{bc}^x\ell_{bc}^y$; at most the area of $\mathcal A_b\cap\mathcal A_c$ whenever $q_{bc}=1$ or $q_{cb}=1$. \\[0.3em]
$\overline{x}_{bc}$ & $\mathbb{R}_{\geq 0}$ & Back endpoint of the intersection calculation in the $x$-direction, bounded by $\overline{x}_{bc}\leq\min\{x_b+\hat{x}_b,x_c+\hat{x}_c\}$. \\[0.3em]
$\underline{x}_{bc}$ & $\mathbb{R}_{\geq 0}$ & Front endpoint of the intersection calculation in the $x$-direction, bounded by $\underline{x}_{bc}\geq\max\{x_b,x_c\}$. \\[0.3em] $\overline{y}_{bc}$ & $\mathbb{R}_{\geq 0}$ & Right endpoint of the intersection calculation in the $y$-direction, bounded by $\overline{y}_{bc}\leq\min\{y_b+\hat{y}_b,y_c+\hat{y}_c\}$. \\[0.3em] 
$\underline{y}_{bc}$ & $\mathbb{R}_{\geq 0}$ & Left endpoint of the intersection calculation in the $y$-direction, bounded by $\underline{y}_{bc}\geq\max\{y_b,y_c\}$. \\[0.3em] $\ell_{bc}^x$ & $\mathbb{R}_{\geq 0}$ &At most the length of the overlap of the projections of $b$ and $c$ onto the $x$-axis whenever $q_{bc}=1$ or $q_{cb}=1$: $0\leq\ell_{bc}^x\leq\overline{x}_{bc}-\underline{x}_{bc}+L(1-q_{bc}-q_{cb})$. \\[0.3em] $\ell_{bc}^y$ & $\mathbb{R}_{\geq 0}$ & At most the length of the overlap of the projections of $b$ and $c$ onto the $y$-axis whenever $q_{bc}=1$ or $q_{cb}=1$: $0\leq\ell_{bc}^y\leq\overline{y}_{bc}-\underline{y}_{bc}+W(1-q_{bc}-q_{cb})$. \\[0.3em] 
$\gamma_{bc}^{z-}$ & $\{0,1\}$ & For $(b,c)\in\mathcal N$, activates the negative $z$-direction separation condition used to prohibit forbidden stacking. \\[0.3em]
$\gamma_{bc}^{z+}$ & $\{0,1\}$ & For $(b,c)\in\mathcal N$, activates the positive $z$-direction separation condition used to prohibit forbidden stacking. \\[0.3em] 
$M_c$ & $\mathbb{R}_{\geq 0}$ & Total weight of all packed boxes. \\[0.3em] 
\(G_x\) & \(\mathbb R_{\geq 0}\) & Longitudinal first moment of the packed cargo about the container origin: \[ G_x=\sum_{b\in B}m_b \left(x_b+\frac{\hat x_b}{2}\right). \] For \(M_c>0\), the longitudinal cargo center of gravity is \(G_x/M_c\).\\[0.3em]
\(G_y\) & \(\mathbb R_{\geq 0}\) & Transverse first moment of the packed cargo about the container origin: \[ G_y=\sum_{b\in B}m_b \left(y_b+\frac{\hat y_b}{2}\right). \] For \(M_c>0\), the transverse cargo center of gravity is \(G_y/M_c\).\\
\end{longtable}
\end{small}

\section{Details on Allowing Infeasibility During the Search}
\label{appendix:allow-infeasible}

The objective function during the ALNS is defined as follows.

\begin{align} 
\operatorname{obj}_{\tau}(\Pi) &= \sum_{p=1}^{P} \pi_p(\tau) \frac{1}{LWH} {\sum_{b\in B:\, p_{b}=p} u_b\,v_{b}}\label{eq:priority-score-appendix} \\[1mm]
&\quad -\tau^{e_{\mathrm{stack}}}\lambda_{\mathrm{stack}}C_{\mathrm{stack}} -\tau^{e_{\mathrm{pos}}}\lambda_{\mathrm{pos}}C_{\mathrm{pos}} -\tau^{e_{\mathrm{axle}}}\lambda_{\mathrm{axle}}C_{\mathrm{axle}},  \notag
\end{align}
where 
\begin{align}
\tau &\in [0,1] && \text{search progression parameter},\\ 
e_{\mathrm{stack}} &\in \mathbb{R}_{\ge 0} && \text{stacking-penalty exponent},\\ e_{\mathrm{pos}} &\in \mathbb{R}_{\ge 0} && \text{positioning-penalty exponent},\\ 
e_{\mathrm{axle}} &\in \mathbb{R}_{\ge 0} && \text{axle-penalty exponent},\\ 
\lambda_{\mathrm{stack}} &\in \mathbb{R}_{\ge 0} && \text{stacking penalty weight},\\ 
\lambda_{\mathrm{pos}} &\in \mathbb{R}_{\ge 0} && \text{positioning penalty weight},\\ 
\lambda_{\mathrm{axle}} &\in \mathbb{R}_{\ge 0} && \text{axle-load penalty weight},\\ 
C_{\mathrm{stack}} &\in \mathbb{Z}_{\ge 0} && \text{number of stacking constraint violations},\\
C_{\mathrm{pos}} &\in \mathbb{Z}_{\ge 0} && \text{number of positioning constraint violations},\\ 
C_{\mathrm{axle}} &\in [0,1] && \text{normalized distance of the cargo COG from the} \nonumber\\
&&& \text{nearest feasible axle-load region},\\
\pi_p(\tau) &\in [0,1] && \text{weight associated with priority level } p .
\end{align}

More precisely, 
\begin{align} 
\tau &= \frac{\text{elapsed runtime}}{\text{total runtime}}, \\[2mm]
C_{\mathrm{stack}} &= \Bigl| \bigl\{ (b,c)\in \mathcal{N}: u_b=u_c=1, \operatorname{area}(\mathcal A_b\cap \mathcal A_c ) \neq 0,\, z_b+\hat z_b\in[z_c-g,z_c] \bigr\} \Bigr|\\[2mm]
&= \Bigl| \Bigl\{ (b,c)\in B\times B : (b,c) \text{ violates a stacking constraint} \Bigr\} \Bigr|, \\[2mm]
C_{\mathrm{pos}} &= \Bigl| \Bigl\{ (b,c)\in \mathcal R_x : u_b=u_c=1, x_b+\hat{x}_b > x_c+\hat{x}_c \Bigr\} \nonumber\\ &\qquad\cup \Bigl\{ (b,c)\in \mathcal R_z : u_b=u_c=1, z_b+\hat{z}_b > z_c+\hat{z}_c \Bigr\} \Bigr| \\[2mm]
&= \Bigl| \Bigl\{ (b,c)\in B\times B : (b,c) \text{ violates a positioning constraint} \Bigr\} \Bigr|.
\end{align}

The priority weights are given by 
\begin{equation}
\pi_p(\tau) = \frac{ (1- \tau^{e_{\mathrm{priority}}}) +  \tau^{e_{\mathrm{priority}}}\,\beta^{p-1}}{\displaystyle \sum_{p'=1}^{P} \left[ (1- \tau^{e_{\mathrm{priority}}}) +  \tau^{e_{\mathrm{priority}}}\,\beta^{p'-1} \right] }, \qquad p=1,\dots,P, \label{eq:weights} \end{equation}
where 
\begin{align} P &\in \mathbb{Z}_{>0} && \text{number of priority levels},\\
\beta &\in \mathbb{R}_{\geq 1} && \text{lexicographic sharpness parameter},\\ 
e_{\mathrm{priority}} &\in \mathbb{R}_{\ge 0} && \text{priority exponent}.
\end{align}

In particular, for the weight associated with priority level \(p\) it holds that \(\pi_p(0) = \frac{1}{P}\) and \(\pi_p(1)= \frac{\beta^{p-1}}{\sum_{p'=1}^P\beta^{p'-1}}\).
\medskip

\noindent
Regarding the scaling of this objective function, observe that \[{\displaystyle \sum_{b\in B:\, p_{b}=p} u_b\,v_{b}} /({LWH}) \in [0,1]\, ,\] while \(C_{\mathrm{stack}}\) and \(C_{\mathrm{pos}}\) are non-negative integers. Hence, as time elapses and \(\tau\) approaches \(1\), one violation of the stacking or positioning constraints has a high impact on the objective function. Thus, the removal of this violation is the most beneficial step for the algorithm towards the end of the runtime. Similarly, \(C_{\mathrm{axle}}\) also contributes the most at the end of the optimization.

\section{Infeasibility and Upper Bounds on the Volume Utilization of Some Extended BR Instances}
\subsection{Infeasibility}\label{ssec:infeasible_t3+t4+t5}
In Test Cases~3--5, the priority constraints are active. This means that all boxes with highest priority need to be packed for a feasible solution. However, for some of the instances the total weight of all boxes with high priority exceeds the permissible cargo-weight limit. Thus, no feasible solution can exist for these instances. More precisely,  for Test Cases~3 and 5 instance number 58 from the BR2 class is infeasible and for Test Case~4 instances number 2, 14, 36, 49, 69 and 86 are infeasible among the BR1 class and for the BR2 class instances number 8, 19 and 68 are infeasible.

\subsection{Upper Bounds on BR1 instances in Test Case~5 with strict stacking}\label{ssec:upper_t5}
The BR1 instances consist of three different box types. In Test Case~5 with strict stacking, one box type is strictly fragile, meaning that no box, including boxes of the same type, may be stacked directly on top of it. Another box type has the highest priority, meaning that all boxes of this type must be packed. Furthermore, the total weight of the packed cargo may not exceed the maximum weight \(M_{\max}\).
\medskip

\noindent
Let \(\mathcal T\) denote the set of all box types. For a type \(t \in \mathcal T\), let \(n_t, l_t, w_t, h_t, \mathcal O_t, v_t, m_t\) denote the quantity, length, width, height, set of allowed rotations, volume, and weight of boxes of that type, respectively. Furthermore, let \(t_p\in \mathcal T\) denote the box type with the highest priority. The total volume and weight of all mandatory boxes are \(V_{\mathrm{prio}} =  n_{t_p} v_{t_p}, M_{\mathrm{prio}} =  n_{t_p} m_{t_p} . \) Due to the total weight restriction, the volume that can be contributed by the remaining box types is bounded from above by the value of a fractional knapsack problem with capacity \(M_{\max}-M_{\mathrm{prio}}\), where each non-priority box is an item with weight \(m_t\) and value \(v_t\). Let \(V_{\mathrm{non\text{-}prio}}^{\mathrm{UB}}\) denote the optimal objective value of this relaxation. Then, the total volume that can be packed in an instance cannot exceed \(V_{\mathrm{prio}}+V_{\mathrm{non\text{-}prio}}^{\mathrm{UB}}\).
\medskip

\noindent
Let \(t_f\in\mathcal T\) denote the strictly fragile box type. Since no box may be stacked above a strictly fragile box and full support is required, the horizontal footprints of the packed strictly fragile boxes must be pairwise non-overlapping. Let \( A_{\min} = \min_{\mathscr o\in \mathcal O_{t_f}} l_{t_f}^{\mathscr o}w_{t_f}^{\mathscr o} \) denote the smallest admissible footprint area of a strictly fragile box. An upper bound on the number of strictly fragile boxes that can appear in the packing is \[ n_{f}^{\mathrm{UB}} = \min\!\left\{\left\lfloor\frac{LW}{A_{\min}}\right\rfloor, \,n_{t_f} \right\}. \] Hence, the volume contributed by strictly fragile boxes is bounded from above by \( V_{\mathrm{fragile}}^{\mathrm{UB}} = n_f^{\mathrm{UB}}v_{t_f}. \) Let \(V_{\mathrm{non\text{-}fragile}} = \sum_{t\in\mathcal T\setminus\{t_f\}} n_t v_t \) be the total volume of all boxes which are not strictly fragile.
Then, the corresponding volume bound is \( V_{\mathrm{non\text{-}fragile}} + V_{\mathrm{fragile}}^{\mathrm{UB}}.\)
Furthermore, the total volume utilization cannot exceed \(1\). 
Finally, for each instance, the maximal volume utilization can be bounded from above by \[ \min\left\{\frac{V_{\mathrm{non\text{-}fragile}}+V_{\mathrm{fragile}}^{\mathrm{UB}}}{LWH}, \frac{V_{\mathrm{prio}}+V_{\mathrm{non\text{-}prio}}^{\mathrm{UB}}}{LWH}, 1 \right\}. \]

\noindent
When calculating these upper bounds for all instances in the BR1 class, the upper bound on the volume utilization is on average 88.11\%.

\section{Further Details on the Parameter Calibration} \label{s:param-calib-app}
 Configurations were encoded as fixed-length feature vectors and mapped to observed ALNS performance. Categorical decisions were encoded by indicator variables, numerical parameters with wide ranges were logarithmically transformed, and operator pools were represented by aggregate features such as operator-family shares, pool sizes, and mean operator-specific parameter values.
\medskip

\noindent 
 The objective value of a parameter configuration \(\boldsymbol{\theta}\) is computed as the average best feasible volume utilization over all evaluated instances and runs. Specifically, for each instance \(i \in \mathcal{I}\), the best feasible utilization obtained in each of the \(K\) runs is recorded and averaged across the runs. The resulting instance-wise averages are then averaged over all instances. For constrained instances, runs that do not produce a feasible solution contribute a utilization value of zero. Formally, the objective value of a parameter configuration \(\boldsymbol{\theta}\) over a set of instances \(\mathcal{I}\) is given as 
 \[ f(\boldsymbol{\theta};\mathcal{I}) = \frac{1}{|\mathcal{I}|} \sum_{i\in\mathcal{I}} \left( \frac{1}{K} \sum_{k=1}^{K} \mathscr u_{ik}(\boldsymbol{\theta}) \right), \]
 where \(\mathscr u_{ik}(\boldsymbol{\theta})\) is the best feasible utilization obtained for instance \(i\) in run \(k\). For constrained instances, we set \(\mathscr u_{ik}(\boldsymbol{\theta})=0\) if the run does not produce a feasible solution.
\medskip

\noindent
 At each model-based iteration, a surrogate model consisting of 40 randomized regression trees was fitted to all observations obtained at the current fidelity. 
 The predictive mean \(\widehat{\mu}(\boldsymbol{\theta})\) was computed as the mean of the tree predictions, while their sample standard deviation \(\widehat{\sigma}(\boldsymbol{\theta})\) served as an uncertainty estimate. Candidate configurations \(\boldsymbol{\theta}\) were ranked using expected improvement for maximization, which can be computed as
 \[ \operatorname{EI}(\boldsymbol{\theta}) = \left( \widehat{\mu}(\boldsymbol{\theta})-\mathrm y^{\mathrm{best}} \right)\Phi(\frac{\widehat{\mu}(\boldsymbol{\theta})-\mathrm y^{\mathrm{best}}}{\widehat{\sigma}(\boldsymbol{\theta})}) + \widehat{\sigma}(\boldsymbol{\theta})\phi(\frac{\widehat{\mu}(\boldsymbol{\theta})-\mathrm y^{\mathrm{best}}}{\widehat{\sigma}(\boldsymbol{\theta})}), \qquad \text{ if } \widehat{\sigma}(\boldsymbol{\theta})>0, \] 
 where \(\mathrm y^{\mathrm{best}}\) is the best objective value observed at the current fidelity, and \(\Phi\) and \(\phi\) denote the cumulative distribution function and the  probability density function of the standard normal distribution, respectively. The first term promotes exploitation of configurations with high predicted improvement, whereas the second promotes exploration of configurations with high predictive uncertainty.  Each candidate pool contained newly sampled configurations as well as mutations and crossovers of promising incumbents. Table~\ref{tab:tuner-parameters} shows the possible parameter ranges during parameter calibration.

\begin{table*}[t] 
\centering 
\caption{Possible parameter ranges during parameter calibration. Parameters in the lower part of the table were only active for constrained instance families.}
\label{tab:tuner-parameters} 
\small 
\begin{tabular}{lll} 
\hline
Category & Parameter & Values / Range \\
\hline
Acceptance & Initial temperature $T_0$ & $[10^{-5}, 5\times10^{-2}]$  \\ 
& Minimum temperature & $[10^{-9},10^{-3}]$  \\
\hline
Adaptive operator selection & Reaction factor $\rho$ & $[0.01,0.9]$  \\
& Reward (improving) $\mathscr r_{\text{imp}}$ & $[1,60]$  \\ 
& Reward (score-identical) $\mathscr r_{\text{eq}}$ & off or $[0.01,6]$  \\ 
& Reward (accepted) $\mathscr r_{\text{acc}}$ & $[0.05,12]$  \\ 
& Reward (rejected) $\mathscr r_{\text{rej}}$ & $[0.01,6]$  \\
\hline 
Block generation & Blocks generated & $[1500,15000]$ \\
\hline 
Constraint handling & Priority exponent $e_{\mathrm{priority}}$ & $[0.25,8]$  \\
& Lexicographic sharpness $\beta$ & $[2,1000]$  \\ 
& Stacking penalty weight $\lambda_{\mathrm{stack}}$ & $[0.02,20]$  \\
& Stacking penalty exponent $e_{\mathrm{stack}}$ & $[0.0, 8.0]$\\
& Positioning penalty weight $\lambda_{\mathrm{pos}}$ & $[0.02,20]$  \\
& Positioning penalty exponent $e_{\mathrm{pos}}$ & $[0.0, 8.0]$ \\
& Axle-load penalty weight $\lambda_{\mathrm{axle}}$ & $[0.02,20]$  \\ 
& Axle-load penalty exponent $e_{\mathrm{axle}}$ &   $[0.0, 8.0]$ \\
\hline 
\end{tabular} 
\end{table*}

\section{Further Details on the Configuration of the Algorithm}  \label{s:config-app}
In the final runs of the algorithm, two distinct configurations are used.
One is used for Test Cases~0 and 1, and another one is used for the test cases with more practical constraints, namely Test Cases~2--5. 
The first configuration was tuned on Test Case~1, while the second configuration was tuned on Test Case~3 as this covers most practical constraints but still allows for a high volume utilization. Table~\ref{tab:selected-configurations} shows the characteristics of the used configurations.

\begin{table}[t] \centering \caption{Characteristics of the two selected configurations.} \label{tab:selected-configurations}
\begin{tabular}{lcc}
\hline
 & Configuration 1 & Configuration 2 \\ 
\hline 
Repair operators & 12 & 9 \\
VCS-based repairs & 8 & 1 \\ 
Blinking repairs & 5 & 5 \\
Destroy operators & 4 & 6 \\
Destroy strategies & \makecell{Low volume utilization,\\ random} & \makecell{
Random, \\ violation-based} \\
Further operators &  Swap operators & \\
Reaction factor $\rho$ & 0.2138 & 0.5127 \\
Reward (improving) $ \mathscr r_{\text{imp}}$ & 10.4715 & 50.4790 \\
Reward (score-identical) $\mathscr r_{\text{eq}}$ & 2.7900 & 0.1870 \\
Reward (accepted) $\mathscr r_{\text{acc}}$ & 0.1020 & 9.0920 \\
Reward (rejected) $\mathscr r_{\text{rej}}$ & 0.0360 & 0.0130 \\ 
Initial temperature  $T_0$ & 0.0028 & $1.5\times10^{-5}$ \\
Minimum temperature & $5.19\times10^{-7}$ & $1.75\times10^{-7}$ \\
Blocks generated & 5100 & 1700 \\ 
Priority exponent $e_{\mathrm{priority}}$ & -- & 2.82 \\ 
Lexicographic sharpness $\beta$ & -- & 2.22 \\
Stacking penalty weight $\lambda_{\mathrm{stack}}$ & -- & 0.0201 \\ 
Stacking penalty exponent $e_{\mathrm{stack}}$ & -- & 1.5 \\
Positioning penalty weight $\lambda_{\mathrm{pos}}$ & -- & 10.1981 \\
Positioning penalty exponent $e_{\mathrm{pos}}$ & -- & 4.0 \\
Axle-load penalty weight $\lambda_{\mathrm{axle}}$ & -- & 10.7912 \\
Axle-load penalty exponent $e_{\mathrm{axle}}$ & -- & 1.5 \\
\hline
\end{tabular}
\end{table}

\clearpage

\end{document}

\typeout{get arXiv to do 4 passes: Label(s) may have changed. Rerun}